%% file: main.tex
\documentclass[10pt,twocolumn,letterpaper]{article}

\usepackage{arxiv}

\input{preamble}

\input{fig/drafts/common}

\definecolor{linkblue}{rgb}{0.21,0.49,0.74}
\usepackage[pagebackref,breaklinks,colorlinks,allcolors=linkblue]{hyperref}

\title{\textcolor{pink}{MoMo}: Incremental \textcolor{pink}{Mo}tion \textcolor{pink}{Mo}deling\\%
for Efficient Monocular 4D Gaussian Reconstruction}

\author{Yunze Wei \qquad Lily Goli \qquad Alec Jacobson\\
University of Toronto\\
{\tt\small lulu.wei@mail.utoronto.ca}
}

\usepackage[normalem]{ulem}

\begin{document}
\setbox0\hbox{%
\includegraphics[draft]{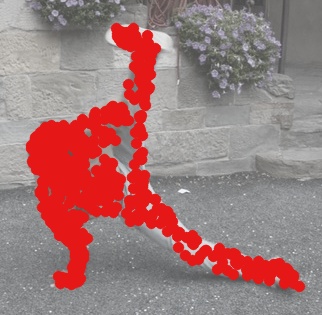}%
\includegraphics[draft]{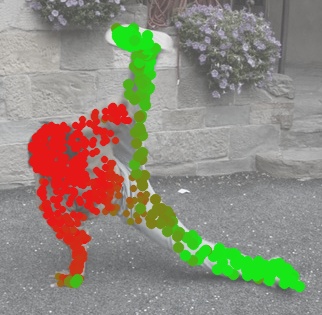}%
\includegraphics[draft]{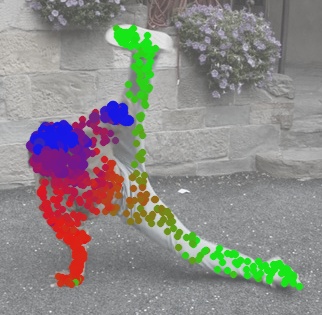}%
\includegraphics[draft]{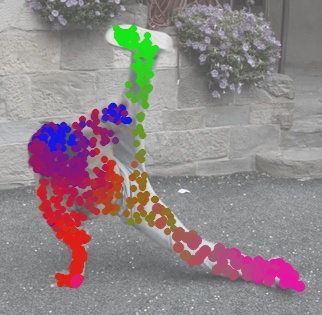}%
\includegraphics[draft]{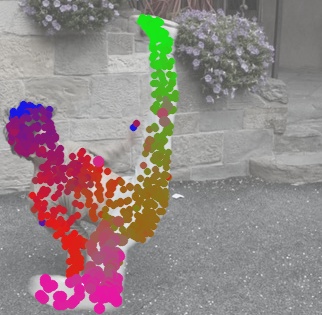}%
\includegraphics[draft]{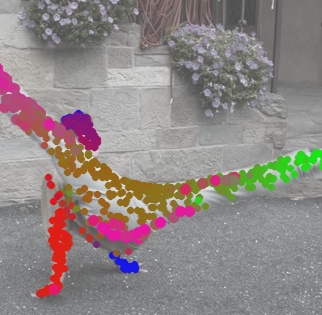}%
\includegraphics[draft]{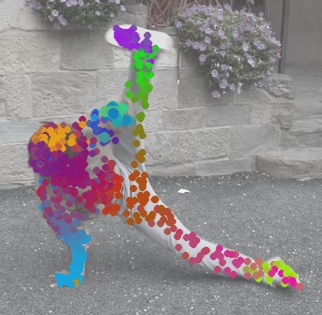}%
\includegraphics[draft]{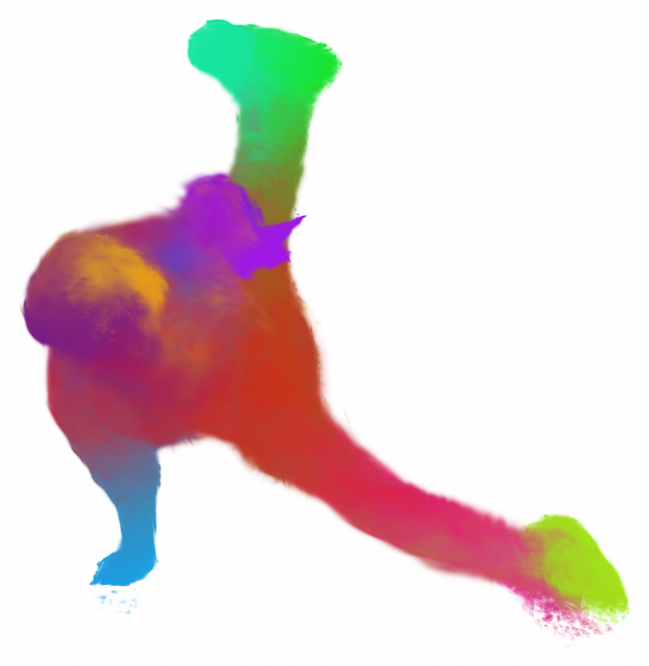}%
\includegraphics[draft]{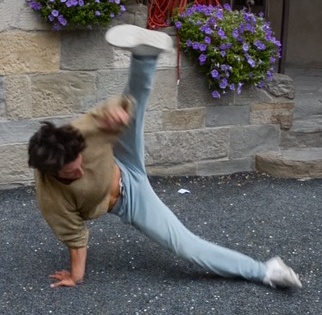}%
\includegraphics[draft]{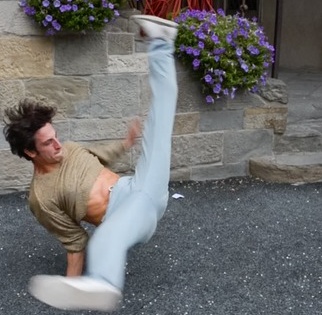}%
\includegraphics[draft]{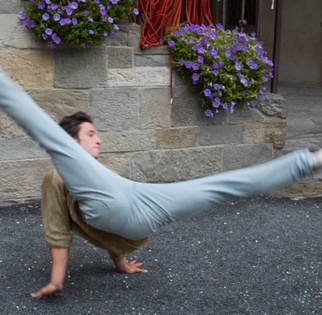}%
\includegraphics[draft]{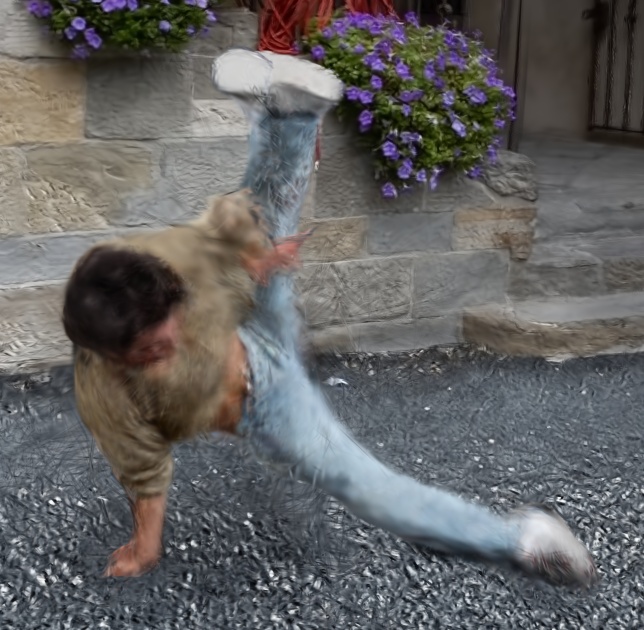}%
\includegraphics[draft]{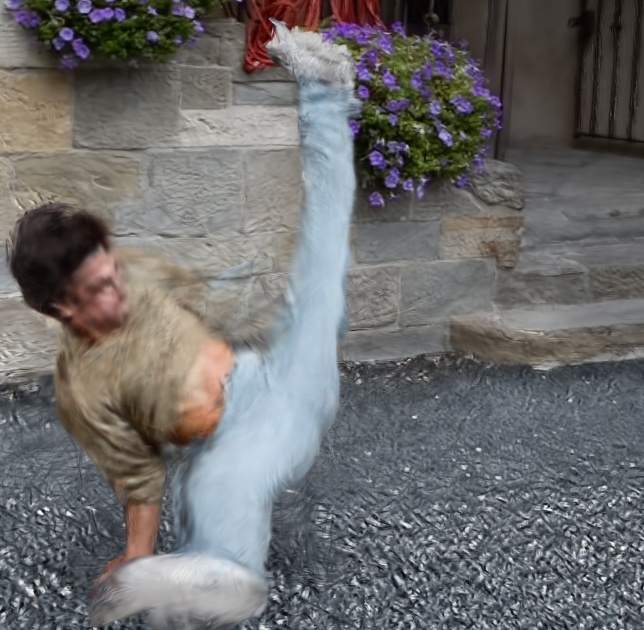}%
\includegraphics[draft]{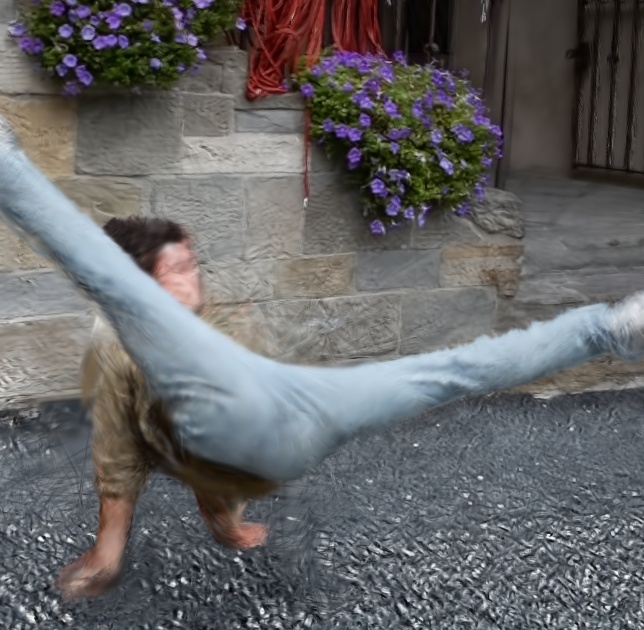}%
\includegraphics[draft]{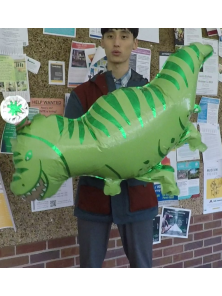}%
\includegraphics[draft]{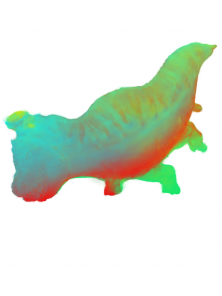}%
\includegraphics[draft]{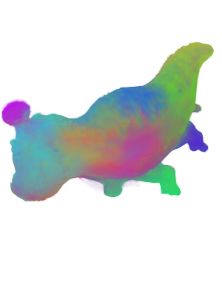}%
\includegraphics[draft]{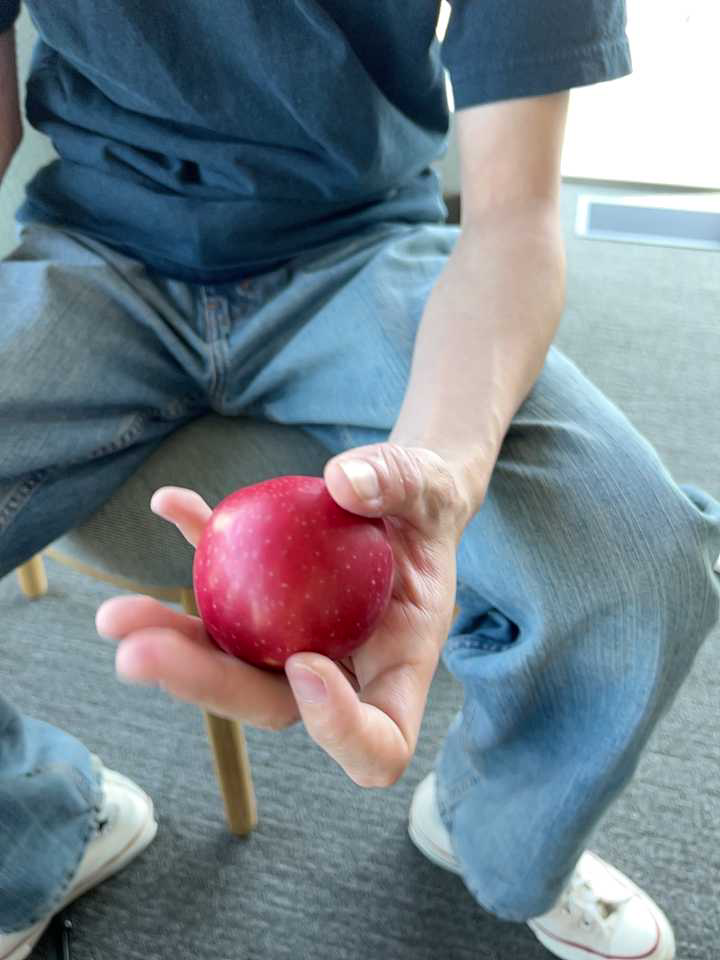}%
\includegraphics[draft]{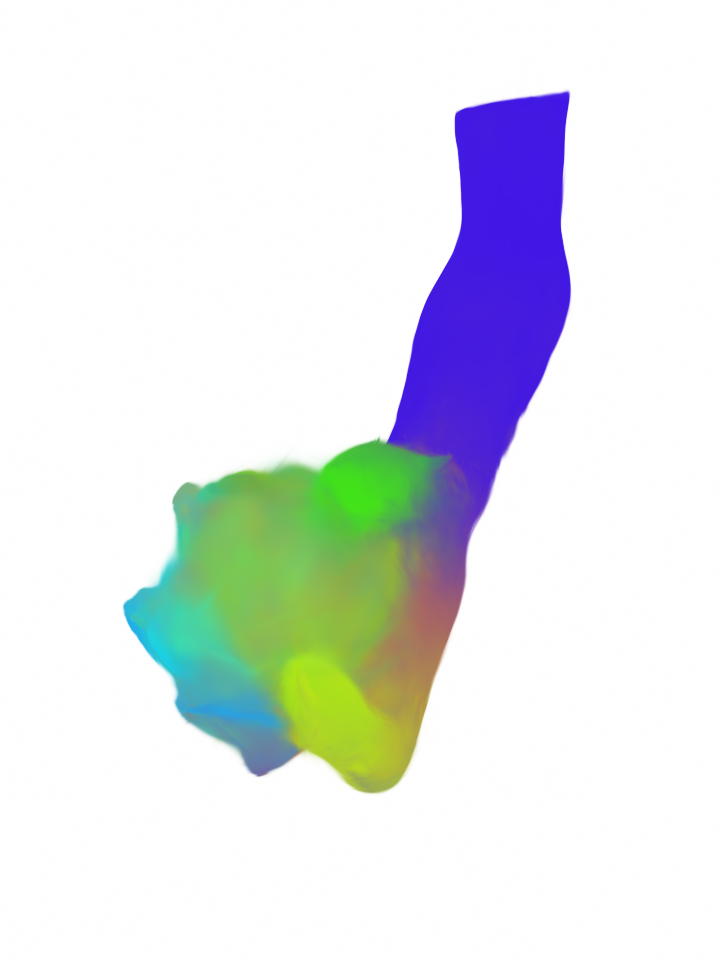}%
\includegraphics[draft]{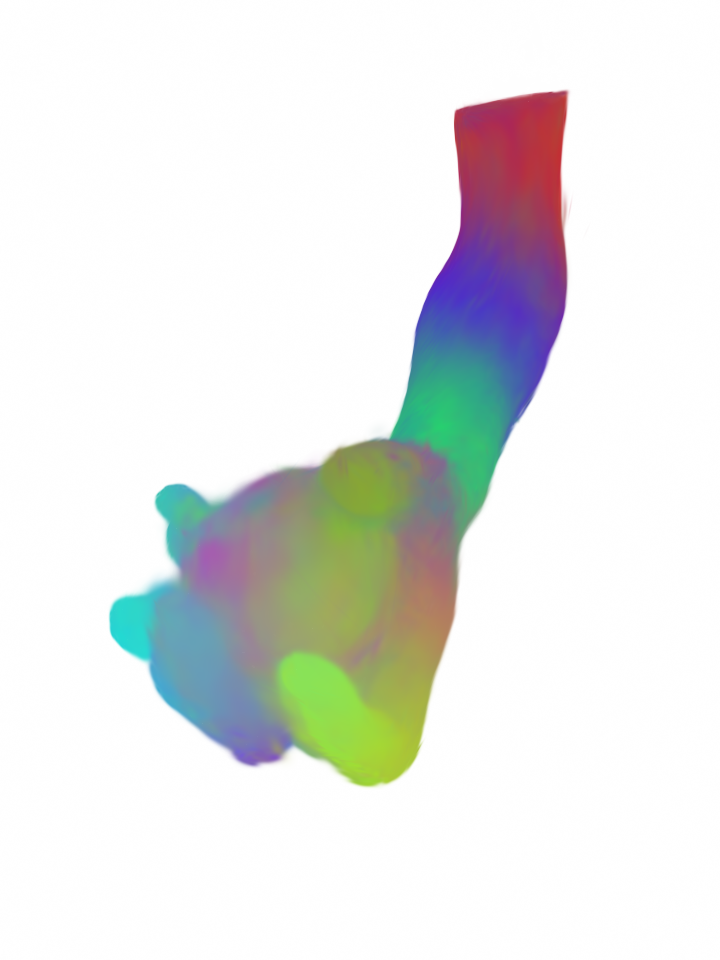}%
\includegraphics[draft]{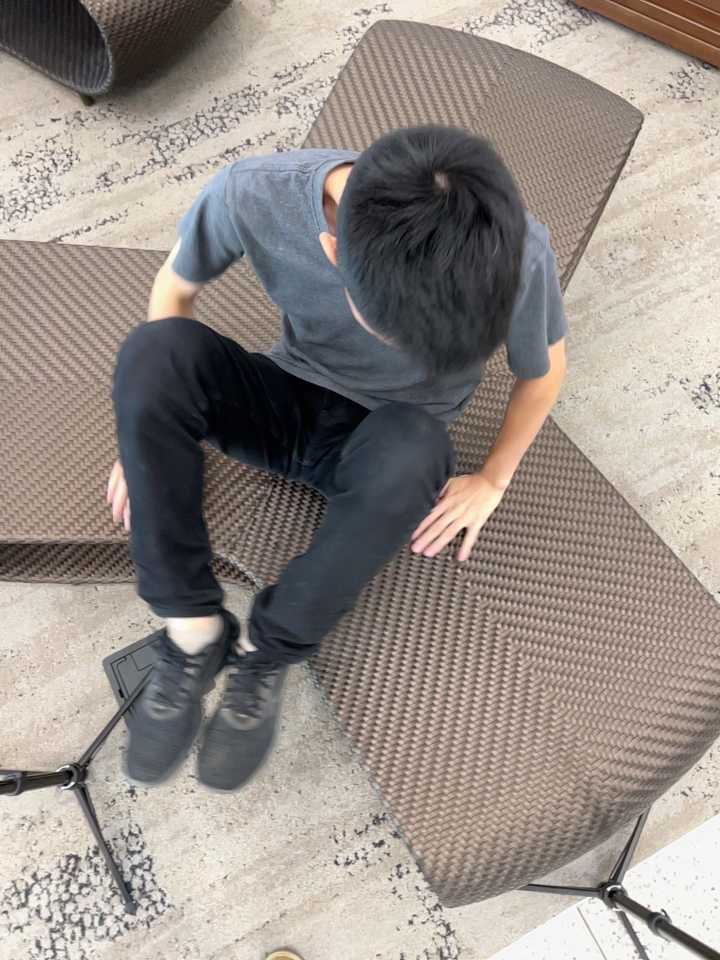}%
\includegraphics[draft]{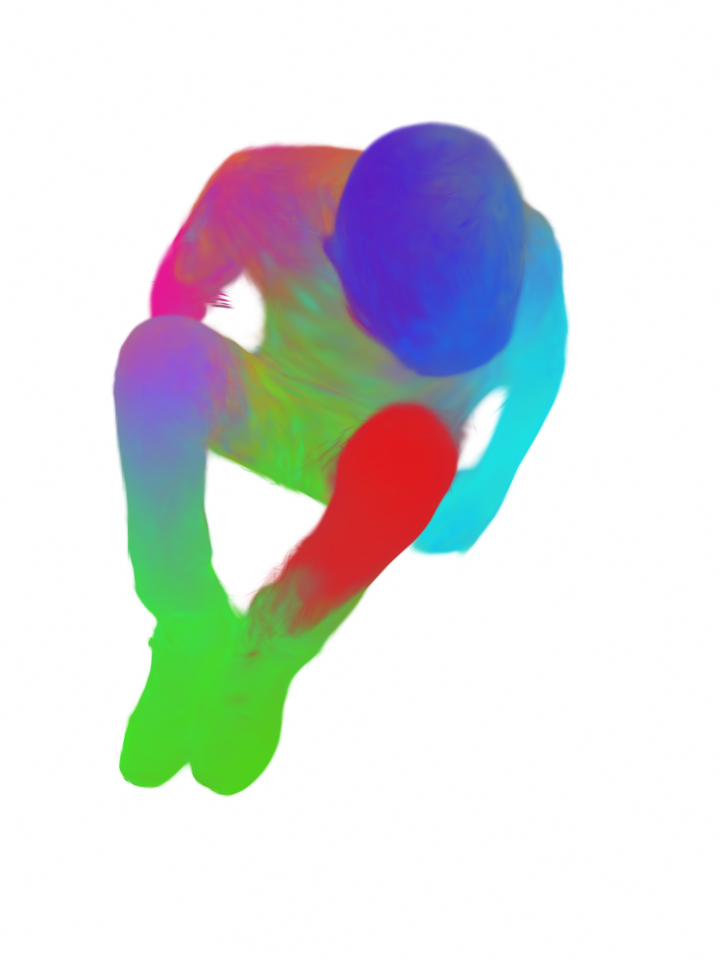}%
\includegraphics[draft]{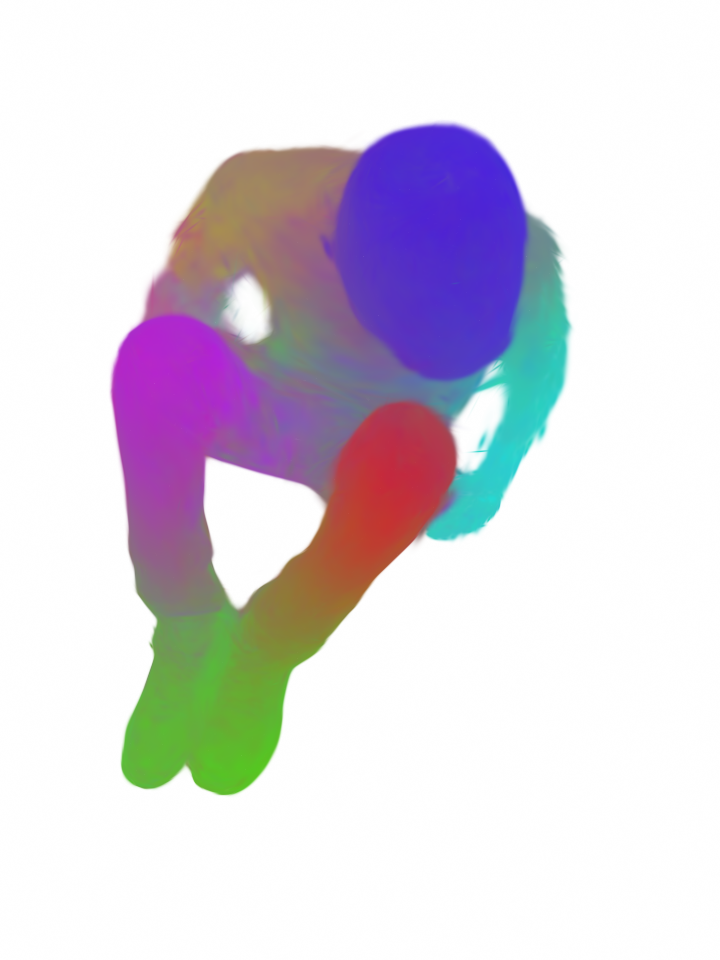}%
\includegraphics[draft]{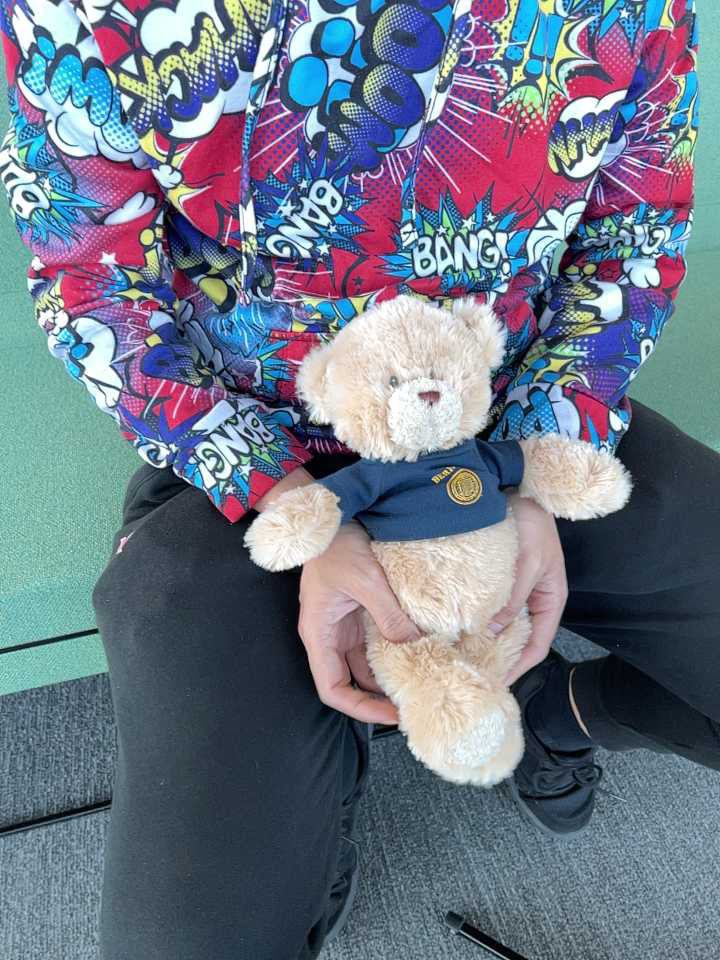}%
\includegraphics[draft]{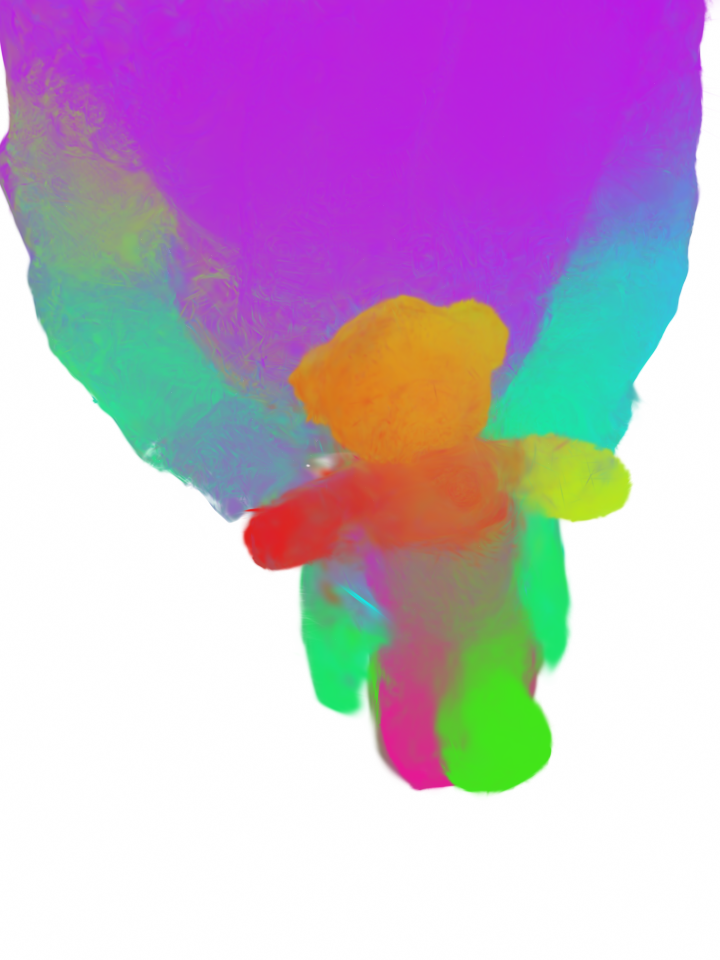}%
\includegraphics[draft]{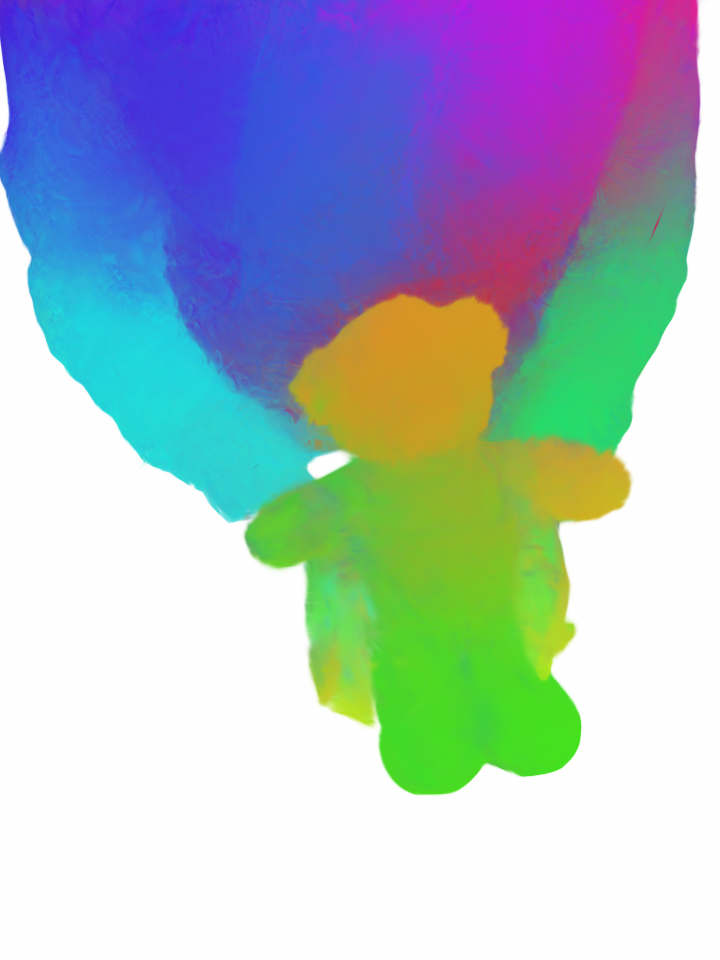}%
\includegraphics[draft]{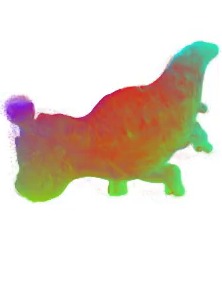}%
\includegraphics[draft]{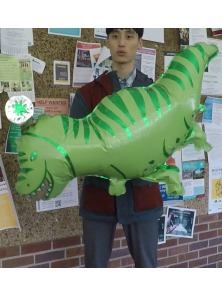}%
\includegraphics[draft]{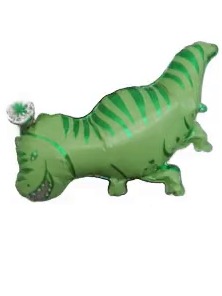}%
\includegraphics[draft]{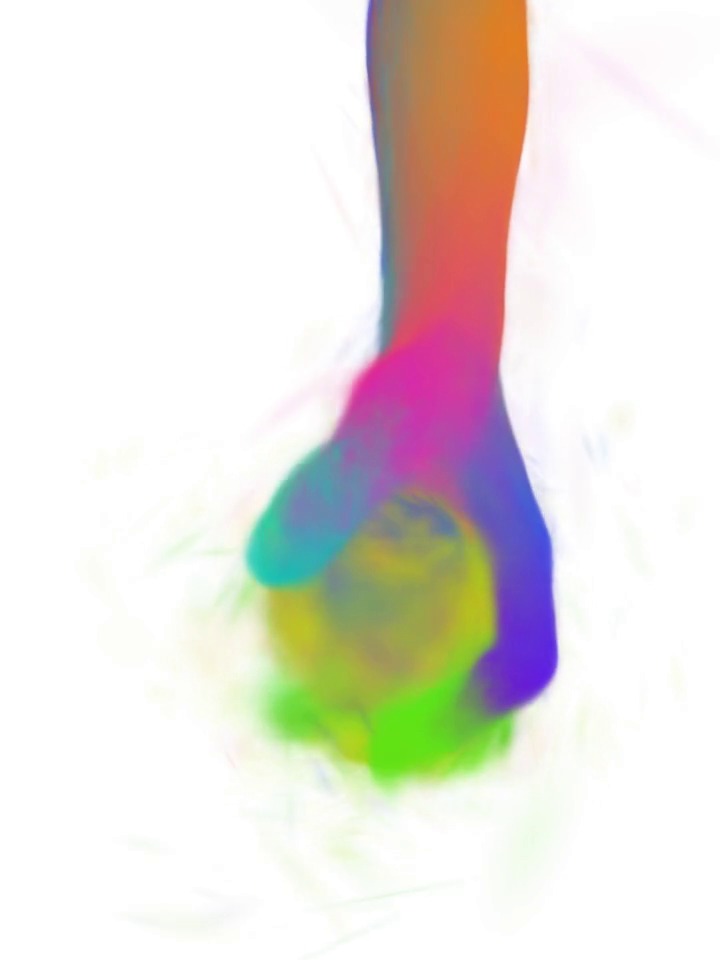}%
\includegraphics[draft]{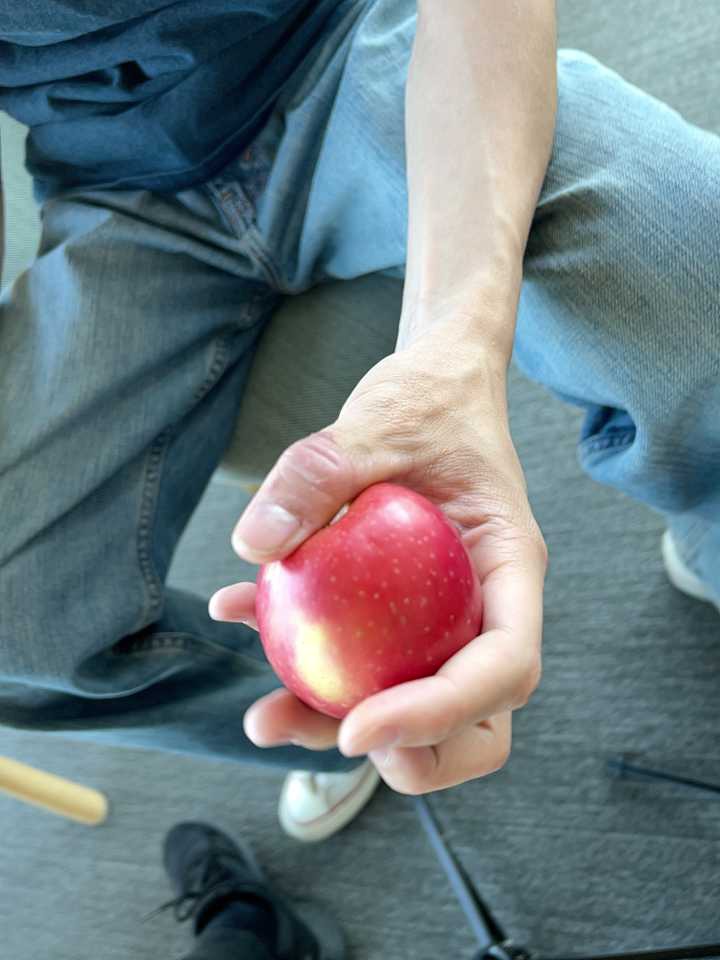}%
\includegraphics[draft]{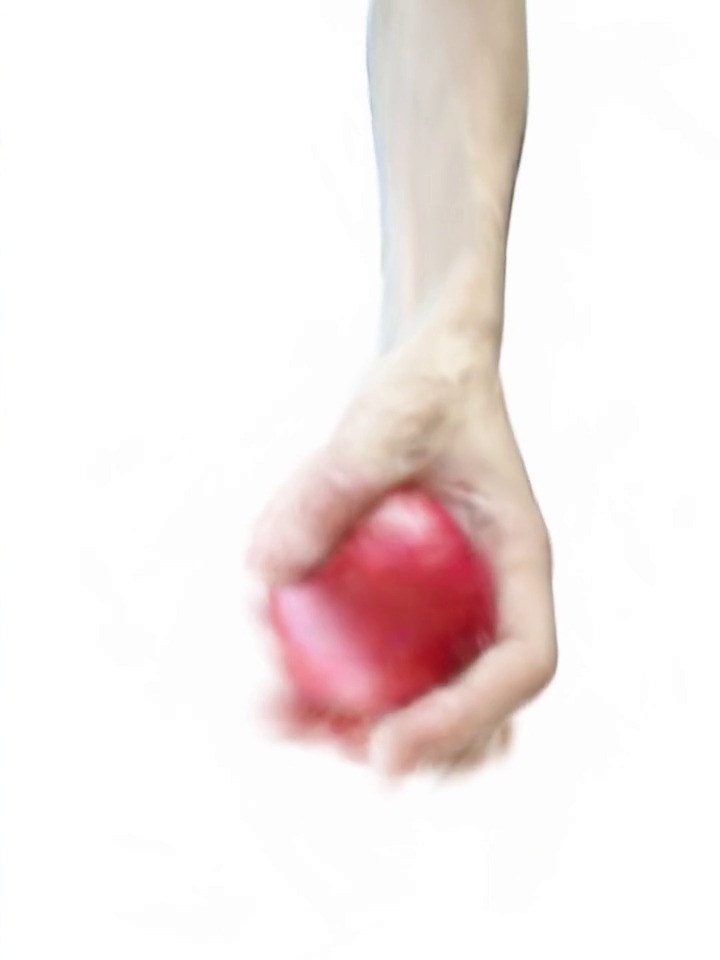}%
\includegraphics[draft]{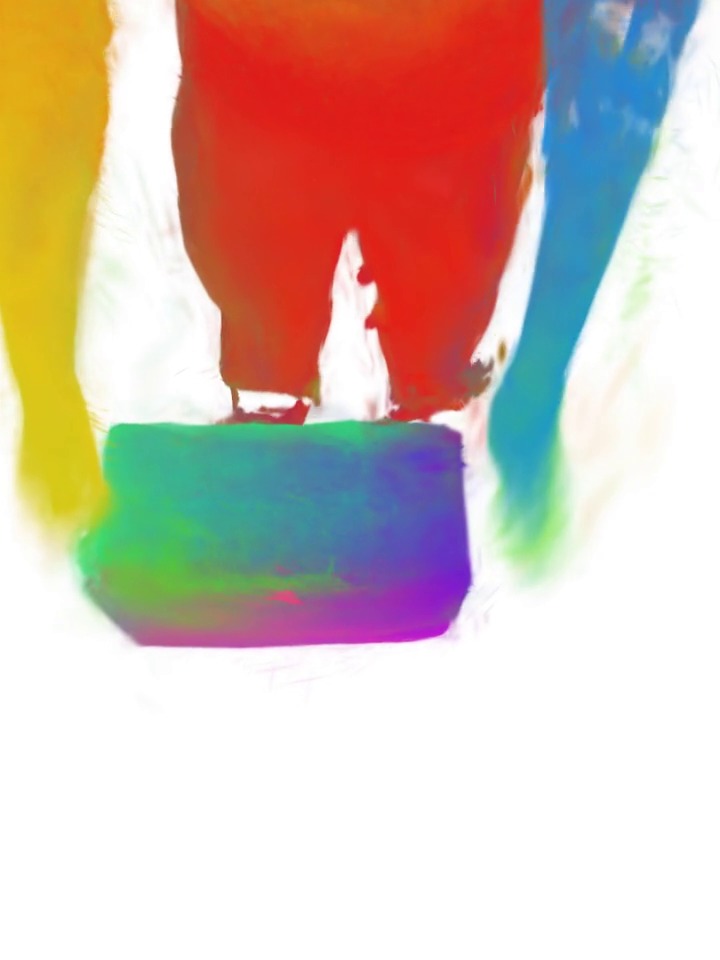}%
\includegraphics[draft]{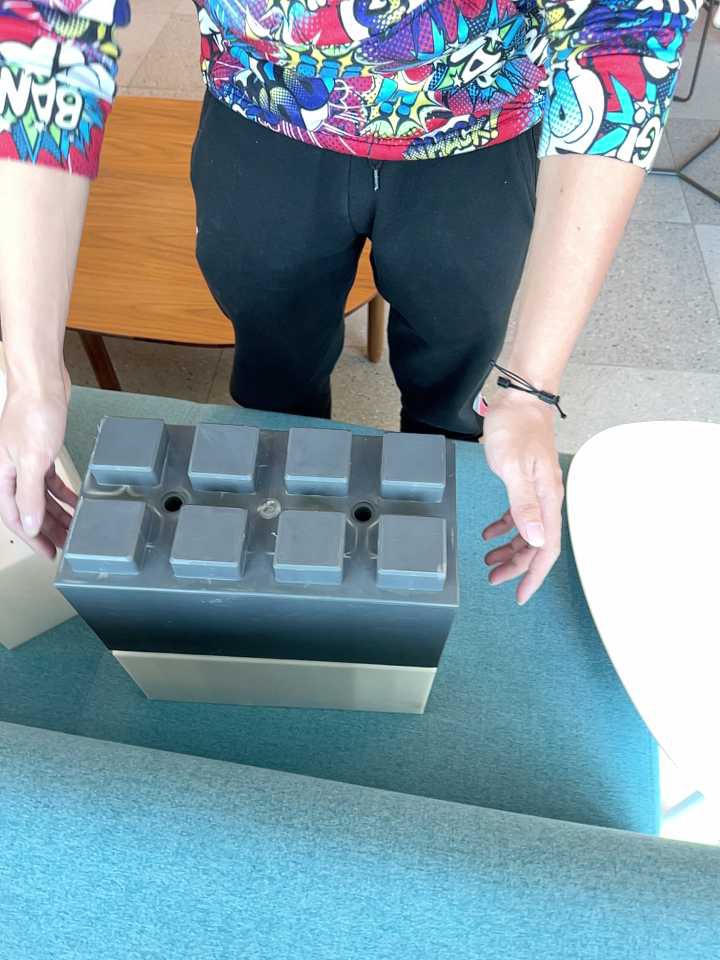}%
\includegraphics[draft]{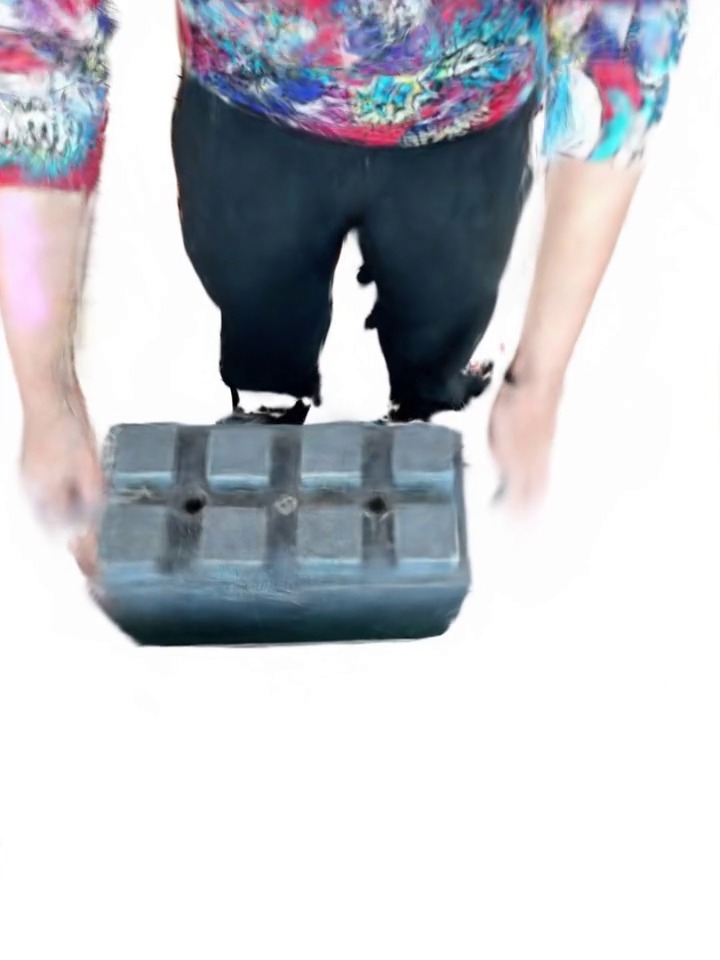}%
\includegraphics[draft]{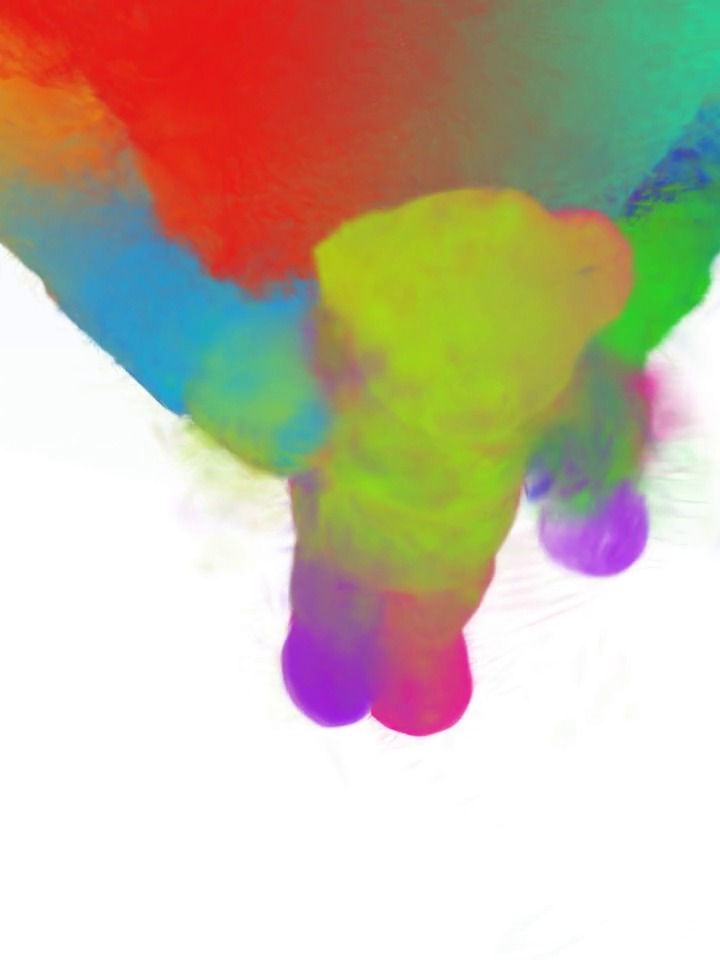}%
\includegraphics[draft]{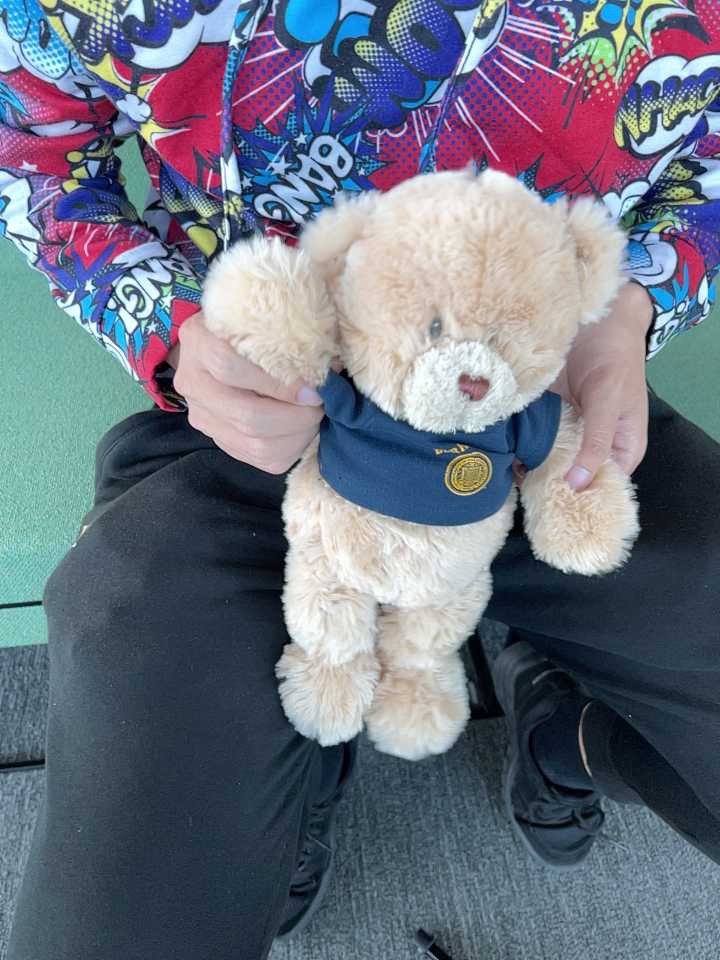}%
\includegraphics[draft]{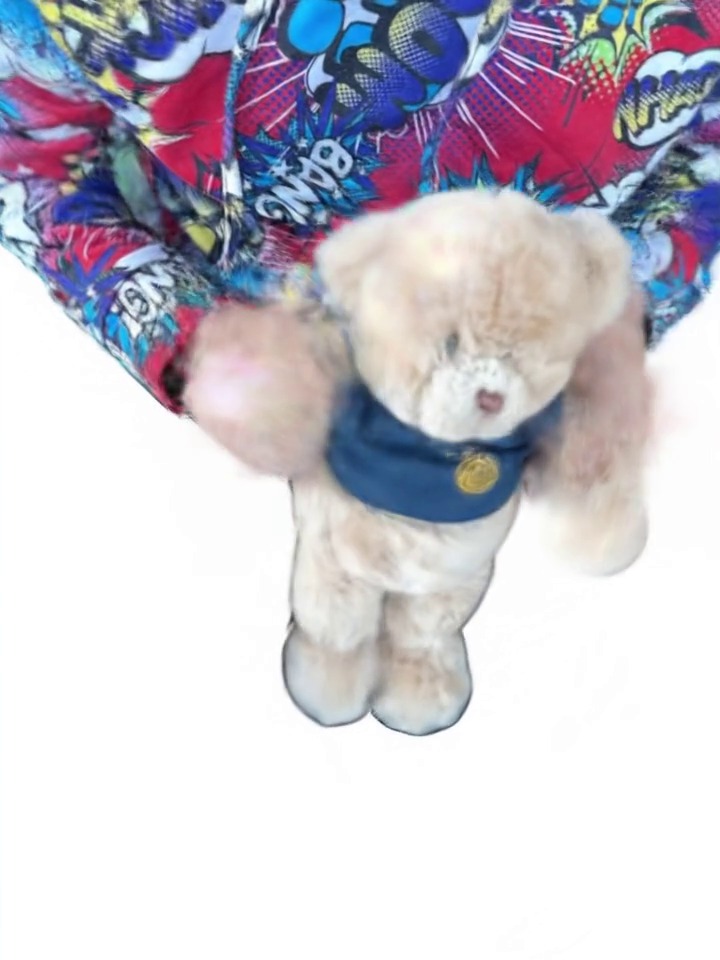}%
\includegraphics[draft]{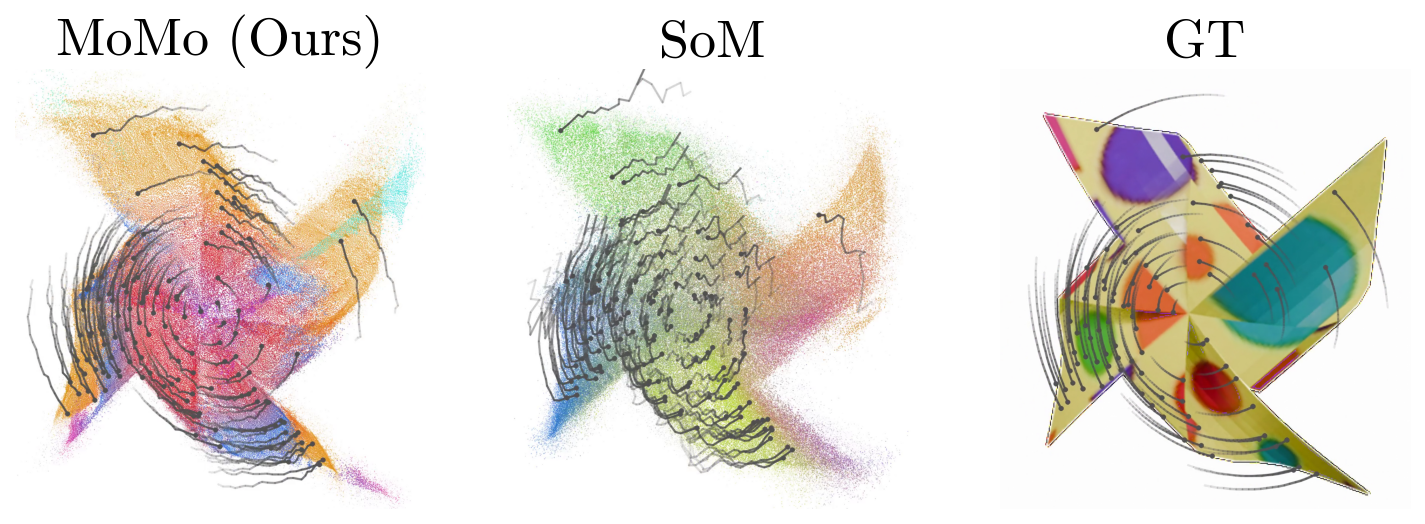}%
\includegraphics[draft]{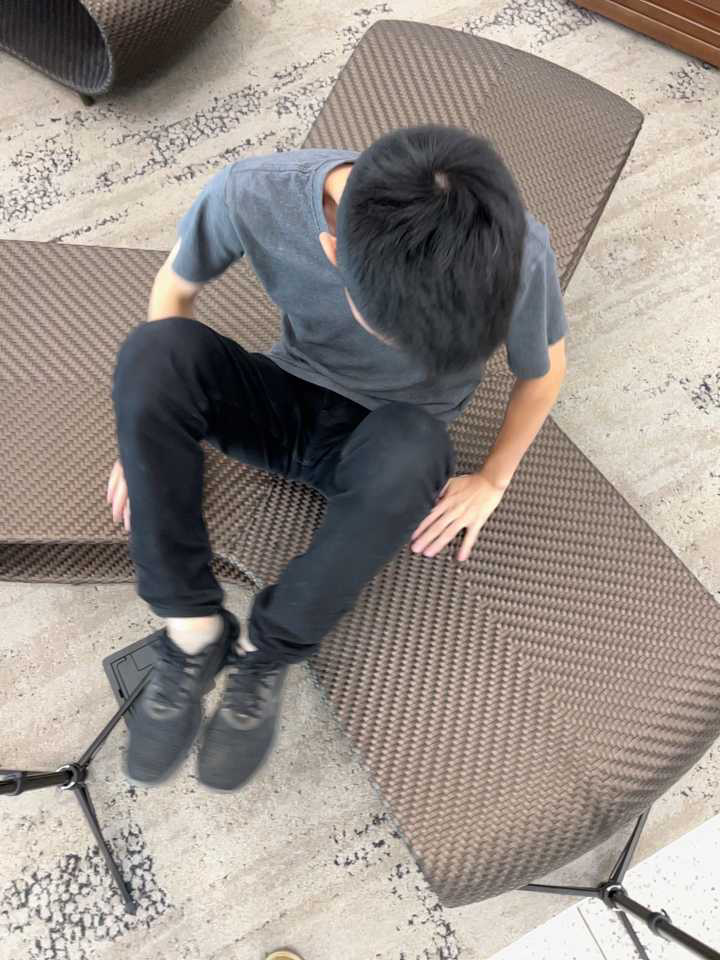}%
\includegraphics[draft]{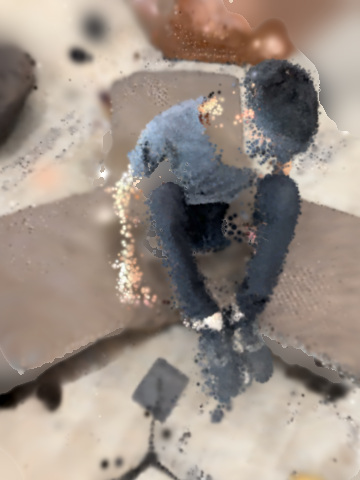}%
\includegraphics[draft]{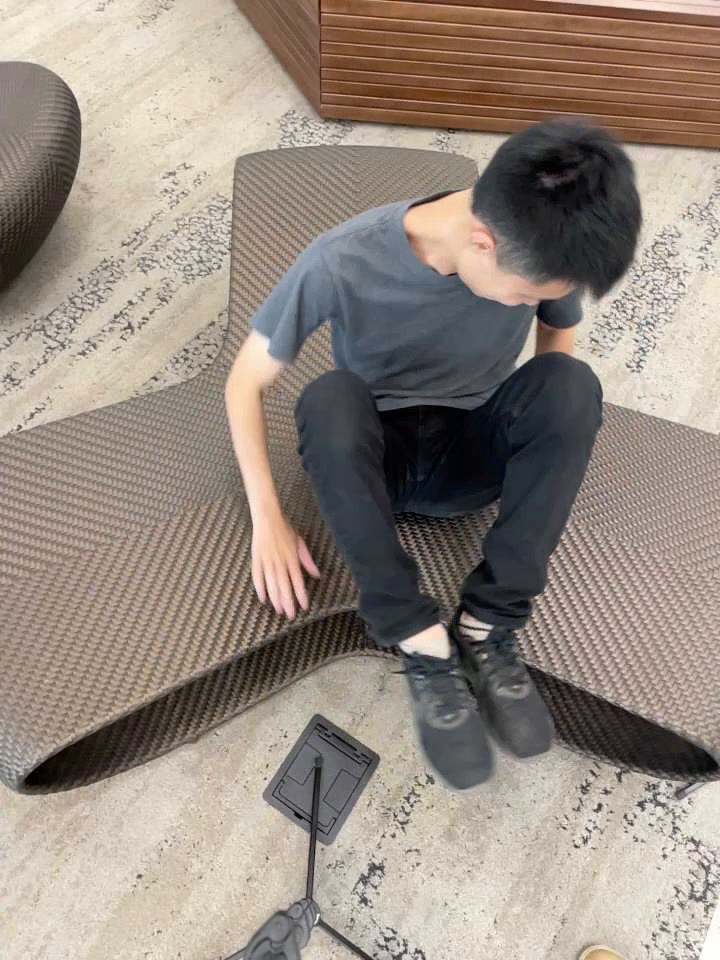}%
\includegraphics[draft]{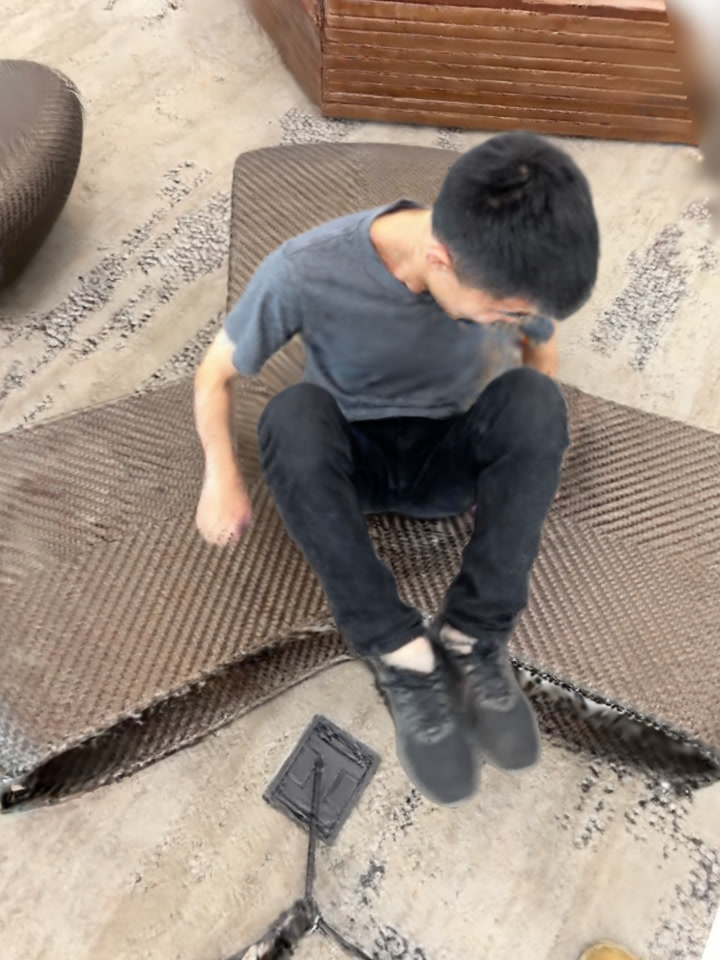}%
\includegraphics[draft]{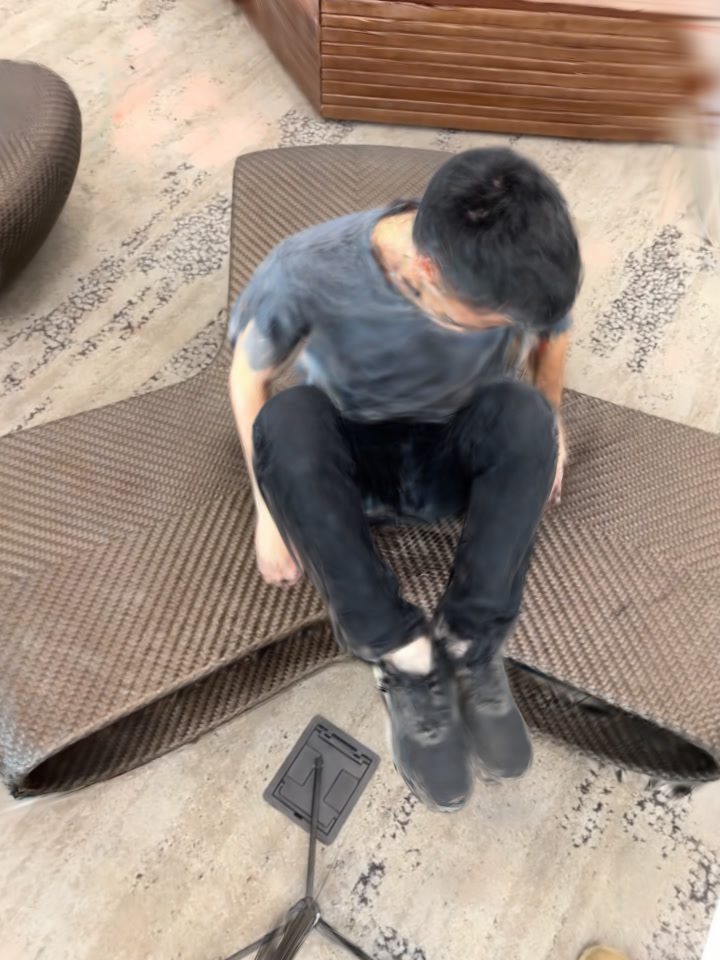}%
\includegraphics[draft]{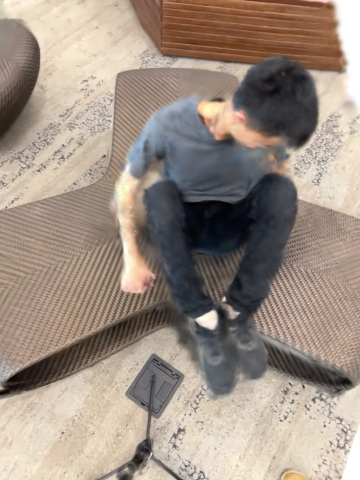}%
\includegraphics[draft]{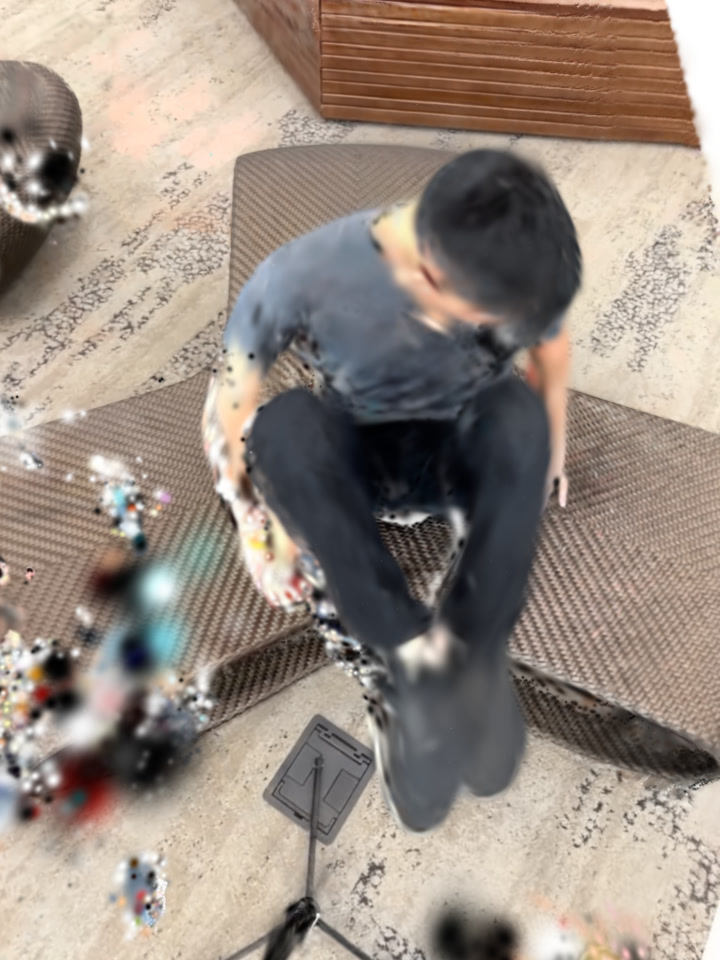}%
\includegraphics[draft]{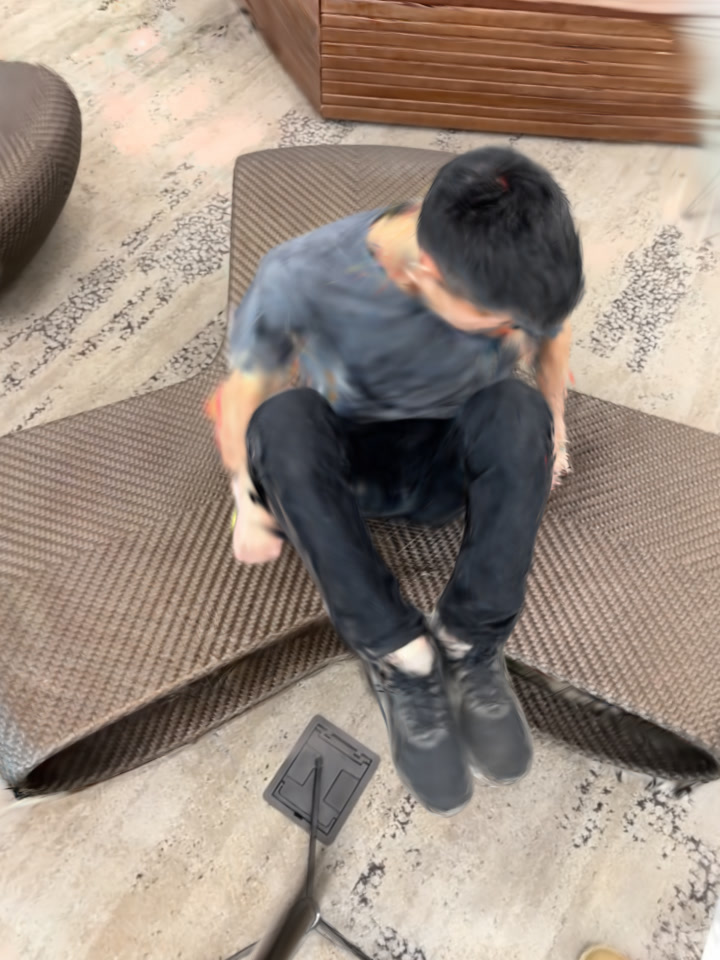}%
}%
\twocolumn[{\renewcommand\twocolumn[1][]{#1}\maketitle\input{fig/teaser/teaser}}]

\input{sec/0_abstract}
\input{sec/1_introduction}

\input{sec/2_related}

\input{sec/4_method}
\input{sec/5_results}
\input{sec/6_conclusion_lily}

\input{sec/7_future}
\input{sec/X_acks.tex}

{
    \bibliographystyle{ieeenat_fullname}
    \bibliography{main}
}

\input{sec/X_suppl}

\end{document}

%% file: preamble.tex
\makeatletter
\providecommand\@LN@col[1]{}
\providecommand\@LN[2]{}
\makeatother

\usepackage{cuted}

\usepackage{currfile}

\usepackage{caption}
\patchcmd{\abstract}{\vspace*{12pt}}{\vspace*{0pt}}{}{}

\usepackage{colortbl}
\definecolor{tabfirst}{rgb}{1, 0.7, 0.7}\definecolor{tabsecond}{rgb}{1, 0.85, 0.7}\definecolor{tabthird}{rgb}{1, 1, 0.7}
\usepackage{algorithm}
\usepackage{algpseudocode}
\usepackage{wrapfig}
\usepackage{tikz}
\usetikzlibrary{arrows.meta}

\AtBeginDocument{%
  \pdfstringdefDisableCommands{%
  }%
}

\definecolor{pink}{HTML}{F47893}

%% file: fig/drafts/common.tex
\usepackage{amssymb,bm,xfp,tikz,pgfplots,adjustbox}
\pgfplotsset{compat=1.17}
\usepgfplotslibrary{fillbetween}
\usetikzlibrary{arrows.meta,positioning,calc,fit,backgrounds,decorations.pathreplacing,shapes.misc,shapes.geometric}
\definecolor{b1}{HTML}{E61717}\definecolor{b2}{HTML}{BCE617}\definecolor{b3}{HTML}{17E66A}
\definecolor{b4}{HTML}{176AE6}\definecolor{b5}{HTML}{BC17E6}
\definecolor{t1}{HTML}{1F77B4}\definecolor{t2}{HTML}{FF7F0E}\definecolor{t3}{HTML}{2CA02C}\definecolor{t4}{HTML}{D62728}\definecolor{t5}{HTML}{9467BD}
\colorlet{momo}{pink}\definecolor{som}{HTML}{00843D}
\definecolor{ink}{HTML}{2B2B2B}\definecolor{soft}{HTML}{8A8A8A}
\definecolor{pa}{HTML}{E8EEF7}\definecolor{pb}{HTML}{EFE8F4}\definecolor{pc}{HTML}{E6F2EC}\definecolor{pd}{HTML}{FBEFE6}
\newcommand{\IMG}{img}

\tikzset{
  arr/.style={-{Stealth[length=4pt,width=3.5pt]}, line width=0.7pt, ink},
  thinarr/.style={-{Stealth[length=3pt,width=2.6pt]}, line width=0.5pt, ink},
  box/.style={draw=ink, line width=0.6pt, rounded corners=2pt},
  chip/.style={draw=ink!70, line width=0.5pt, rounded corners=3pt, fill=white, align=center, inner sep=2.5pt, font=\scriptsize},
  lab/.style={font=\footnotesize, align=center, inner sep=1pt},
  slab/.style={font=\scriptsize, align=center, inner sep=1pt},
  hdr/.style={font=\small\bfseries, inner sep=1pt},
  fc/.style={chip, font=\scriptsize, text width=#1, minimum height=0.62cm},
  pchip/.style={chip, font=\footnotesize, minimum height=0.8cm, text width=#1, inner sep=2pt},
  every node/.append style={execute at begin node={\hyphenpenalty=10000\exhyphenpenalty=10000}},
}

\tikzset{toy3d/.style={x={(1cm,0cm)}, y={(0.42cm,0.3cm)}, z={(0cm,1cm)}, scale=#1}, toy3d/.default=0.75,
  tr/.style={line width=0.9pt, line cap=round, line join=round}, tdot/.style={circle, inner sep=0, minimum size=#1}, tdot/.default=2.8pt}

%% file: fig/teaser/teaser.tex
\begin{center}\kern-12pt\captionsetup{type=figure}
\adjustbox{max width=\linewidth}{%
\begin{tikzpicture}[x=1cm,y=1cm]
\def\IMG{fig/teaser}
\def\o{0.09}\def\p{0.08}\def\g{0.06}\def\dw{0.4}\def\G{0.25}\def\lb{0.4}
\def\ar#1{\sbox0{\includegraphics[height=1cm]{\IMG/teaser5_bdf_#1}}\pgfmathsetmacro\a{\wd0/28.4528}}
\ar{in0.jpg}\let\ac\a \ar{coefs.png}\let\af\a \ar{K1.jpg}\let\ak\a
\pgfmathsetmacro\d{\lb+2*\p}
\pgfinterruptpicture\global\setbox2=\hbox{\small Motion coefficients}\endpgfinterruptpicture\pgfmathsetmacro\wl{(\wd2+3pt)/28.4528}\pgfmathsetmacro\R{17.13-6*\o-2*\p-3*\g-\dw-3*\G+5*\ak*\d}
\pgfmathsetmacro\H{\R/(2*\ac+\af+5*\ak)}\pgfmathsetmacro\H{\af*\H<\wl ? (\R-\wl)/(2*\ac+5*\ak) : \H}
\pgfmathsetmacro\hp{\H-\d}\pgfmathsetmacro\cx{max(\wl-\af*\H,0)/2}
\tikzset{im/.style={anchor=north west, inner sep=0.25pt, draw=black, line width=0.5pt}, tl/.style={font=\small, inner sep=1.5pt}}
\foreach \i in {2,1,0} \node[im] (in\i) at (\i*\o,-\i*\o) {\includegraphics[height=\H cm]{\IMG/teaser5_bdf_in\i.jpg}};
\coordinate (b0) at ($(in0.north east)+(2*\o+\G,0)$);
\node[im] (s1) at ($(b0)+(\p,-\p-\lb)$) {\includegraphics[height=\hp cm]{\IMG/teaser5_bdf_K1.jpg}};
\foreach \k [count=\j] in {2,3} \node[im] (s\k) at ($(s\j.north east)+(\g,0)$) {\includegraphics[height=\hp cm]{\IMG/teaser5_bdf_K\k.jpg}};
\foreach \i in {2,1} \node[im] (k\i) at ($(s3.north east)+(\g+\i*\o,-\i*\o)$) {\includegraphics[height=\hp cm]{\IMG/teaser5_bdf_K4_\i.jpg}};
\node[im] (s4) at ($(s3.north east)+(\g,0)$) {\includegraphics[height=\hp cm]{\IMG/teaser5_bdf_K4.jpg}};
\node[im] (s9) at ($(s4.north east)+(2*\o+\dw,0)$) {\includegraphics[height=\hp cm]{\IMG/teaser5_bdf_K9.jpg}};
\node[tl] at ($(s4.east)+(2*\o+\dw/2,0)$) {$\cdots$};
\foreach \k in {1,2,3,4,9} \node[tl, anchor=south] at (s\k.north) {$K=\k$};
\draw[black, line width=0.8pt] (b0) rectangle ($(s9.east |- k2.south)+(\p,-\p)$) coordinate (b1);
\draw[thinarr] ([yshift=1.5mm]s1.north |- b0) -- ([yshift=1.5mm]s9.north east |- b0) node[tl, anchor=south east, font=\small\itshape] {until error $<\tau$};
\foreach \i in {2,1,0} \node[im] (tv\i) at ($(b1 |- b0)+(\G+\i*\o,-\i*\o)$) {\includegraphics[height=\H cm]{\IMG/teaser5_bdf_tv\i.jpg}};
\node[im] (cf) at ($(tv0.north east)+(2*\o+\G+\cx,0)$) {\includegraphics[height=\H cm]{\IMG/teaser5_bdf_coefs.png}};
\coordinate (yl) at ($(in2.south)+(0,-0.4)$);
\foreach \n/\t in {in0/Input, tv0/Test view, cf/Motion coefficients} \node[tl, anchor=base] at (\n.south |- yl) {\t};
\coordinate (bm) at ($(b0)!0.5!(b1)$); \node[tl, text=momo, anchor=base] at (bm |- yl) {MoMo Bases};
\end{tikzpicture}}

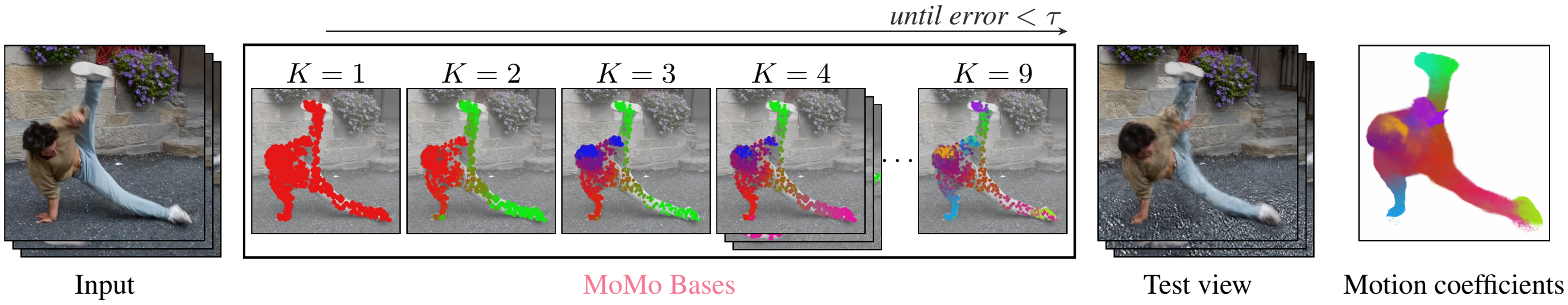
\captionof{figure}{{Our method, MoMo, grows motion bases of a scene one by one, only where the remaining track residual is high, to produce an efficient and regularized motion representation for 4DGS reconstruction. Given an input RGB video, camera poses, depth, and 2D tracks, we output an initialization of motion bases and blending weights for further photometric training. The MoMo Bases panels show the tracked points coloured by their blending weights after each added basis. Video from the DAVIS~\cite{perazzi2016benchmark} dataset.}}\label{fig:teaser}
\end{center}

%% file: sec/0_abstract.tex
\begin{abstract}
  4D reconstruction from a single casual video is highly underconstrained. One of the competitive directions for solving monocular dynamic reconstruction remains the low-rank motion model, popularized by Shape of Motion (SoM). In SoM, the movement of every Gaussian is modelled as a blend of a small set of shared rigid motion bases, which regularizes the reconstruction and keeps it compact. We analyze the behaviour of the motion bases over two monocular reconstruction benchmarks and find that SoM's basis optimization leads to overfitting the training views after a mere three to five bases, and that additional bases do not accurately reflect the rigid body motion in the scenes. To solve these problems, we propose
MoMo, a progressive bases optimization scheme that starts with only one prominent motion per scene and adds a basis only where the remaining track residual is high, optimizing the number of bases for each scene individually. MoMo matches SoM's novel-view quality on the DyCheck and NVIDIA datasets with fewer bases, 8.1 and 6.0 on average instead of 10, and fewer motion parameters, and it assigns its bases to the moving parts of the scene. Results are available at our \href{https://momo-4d.github.io}{project page}.

\end{abstract}

%% file: sec/1_introduction.tex
\section{Introduction and Background}
\label{sec:intro}

Recovering dynamic 3D scenes matters for downstream applications like learning robotic behavior from human demonstrations, autonomous driving, and virtual reality.

\input{fig/drafts/teaser_D}

Casually captured videos often only have access to a single camera view, leading to the underconstrained monocular reconstruction problem.
Despite the rise of feedforward models, the low-rank motion model of Shape of Motion (SoM)~\cite{wang2025shape} remains a promising state-of-the-art methodology. SoM represents the scene with 3D Gaussians~\cite{kerbl20233d} and regularizes their motion through a small set of shared global motion bases. The success of this method can be intuitively understood from the older observation from computer graphics that a large portion of interesting motion in the world can be explained by blending a small number of rigid transformations~\cite{james2005skinning}.

In this paper we show that despite its success in reconstructing the training video, SoM displays severe overfitting to training views, causing extreme visual distortions where the novel view camera is far away from the position of the training camera. We find that Shape of Motion's motion bases regularization is only effective with a surprisingly small number of bases. Across the DyCheck~\cite{gao2022dynamic} and NVIDIA~\cite{yoon2020novel} datasets, the inset figure shows that test-view quality saturates as early as 3 to 5 bases on videos where the novel view camera is far from the training view, indicating overfitting rather than better motion modelling. This also leads to a large number of redundant parameters that do not improve novel view synthesis quality.

\input{fig/combined_sweep}

To demonstrate this visually, we construct a synthetic pinwheel scene (\cref{fig:pinwheel}). With 20 bases, SoM assigns substantial, nearly uniform weight across many bases, failing to reflect the underlying bimodal rotation and blade movements. The additional capacity is instead used to minimize the training-view photometric loss, producing noisy, overfit trajectories.

To solve these problems, we propose MoMo, an incremental optimization scheme for motion modelling, in which the initial bases capture the prominent, low-frequency motion, while additional bases are introduced to explain the remaining residual.
Our process operates solely on the preprocessing stage of initializing motion bases, providing an allocation of bases that better matches the rigid moving parts of a scene.
Our contributions are:
\begin{itemize}
\item{An analysis of SoM’s low-rank motion model on DyCheck and NVIDIA showing that test-view quality saturates after three to five bases, and that further bases spread each Gaussian’s weight almost uniformly across them and overfit the training views instead of faithfully modelling the motion of the 3D tracks.}
\item{MoMo, an incremental motion modelling method that identifies motion bases that align with the kinematic motion in the scene, and improves on the bases as a representation compared to the state of the art. An evaluation on the DyCheck and NVIDIA benchmarks shows that our initialization matches SoM's novel view synthesis quality with fewer bases (8.1 and 6.0 bases on average).}
\end{itemize}

%% file: fig/drafts/teaser_D.tex
\begin{figure}[!t]\centering
\includegraphics[width=\linewidth]{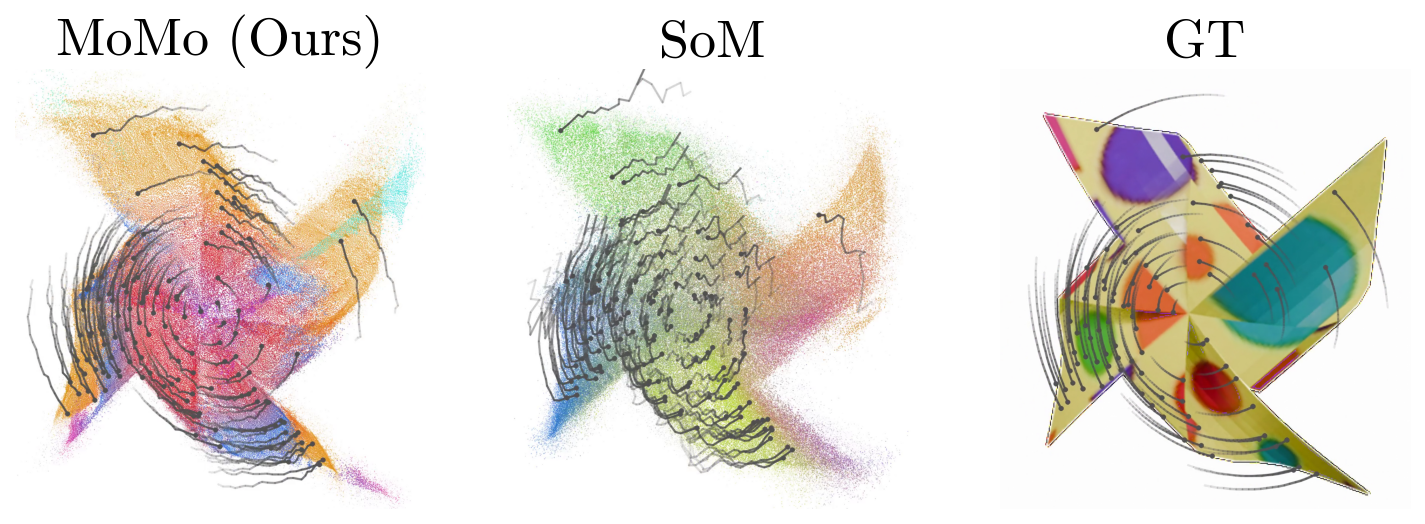}
\caption{ A synthetic pinwheel whose motion is composed of a main rotation and a flapping of the blades along the axial direction. \protect Our blending weights show that the weights for rotation \protect cluster near the centre (red) and the weights for the axial flapping near the blade tips (orange), while SoM incorrectly assigns one basis per blade. }\label{fig:pinwheel}
\end{figure}

%% file: fig/combined_sweep.tex
\begin{wrapfigure}{R}{0.5\linewidth}
  \centering
  \includegraphics[width=\linewidth]{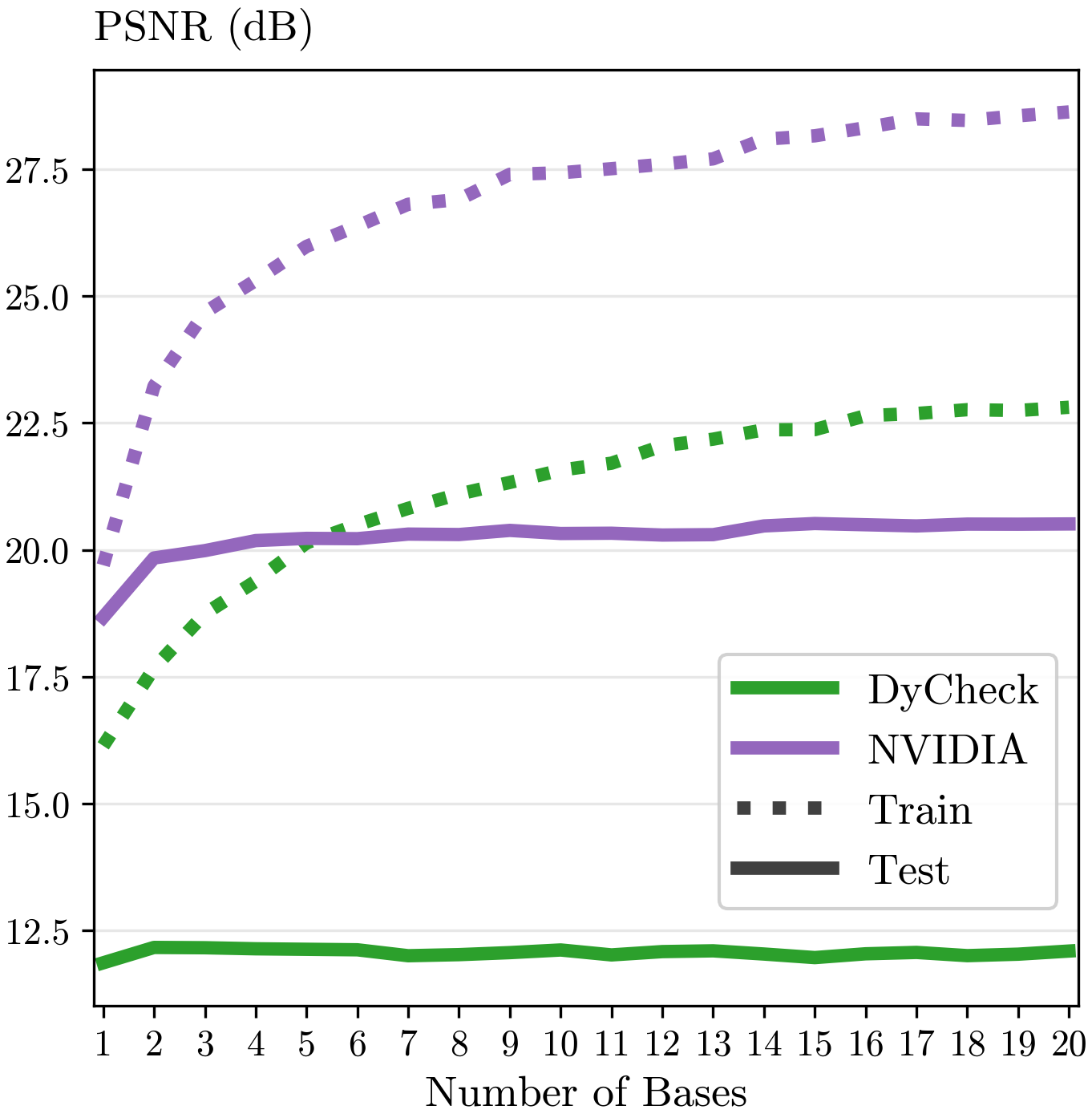}

\end{wrapfigure}

%% file: sec/2_related.tex
\section{Related Work} 

We provide a brief overview of 4D dynamic scene reconstruction from its origins in non-rigid structure from motion, to NeRF-~\cite{mildenhall2021nerf} and 3DGS-~\cite{kerbl20233d} based optimization methods, to the new feedforward models~\cite{wang2026vggt, zhang2026efficiently, karhade2026any4d} which are gaining popularity. We mainly focus on low-rank motion bases, the most relevant line of work.

\subsection{Dynamic Scene Reconstruction}
Many recent methods address the lack of regularization in a single camera view by representing the scene with 3D Gaussians~\cite{kerbl20233d} and optimizing their motion per video using pretrained depth, camera, flow, and track priors~\cite{lei2025mosca, wang2025shape, stearns2024dynamic, wang2025gflow}. Scene motion is typically inferred from tracks extracted by a 2D tracking model such as TAPIR~\cite{doersch2023tapir}, BootsTAP~\cite{doersch2024bootstap}, and CoTracker3~\cite{karaev2024cotracker3}, which are then lifted to 3D using depth and camera predictions~\cite{lin2025depth, piccinelli2024unidepth, schonberger2016structure, depthanything}. Many methods~\cite{wang2025shape, liang2025himor, stearns2024dynamic} require an input mask of the dynamic object, obtained from large segmentation models~\cite{kirillov2023segment, ravi2025sam}, along with the RGB images; others estimate the moving region from epipolar error~\cite{lei2025mosca, wang2025gflow}. More recent work has also used outputs directly obtained from large feed-forward geometry models as priors, such as MegaSam~\cite{li2025megasam}, MASt3R~\cite{leroy2024grounding}, and $\pi^3$~\cite{wang2026pi}. We use the same priors as SoM and change only how the motion bases are initialized from the lifted tracks. 

State-of-the-art literature in 4D monocular reconstruction falls into several paradigms such as per-Gaussian motion parameters \cite{stearns2024dynamic, wang2025gflow, lin2024gaussian, li2024spacetime}, deformation fields that map canonical Gaussians to each frame \cite{yang2024deformable, wu20244d}, sparse control points or motion graphs to which the Gaussians are skinned \cite{huang2024sc, lei2025mosca, zhang2025motion}, and motion bases shared by all Gaussians \cite{kratimenos2024dynmf, wang2025shape, liang2025himor, zhou2025feature4x}. These models can have hundreds of thousands of free-moving trajectories per scene, compared to our low-rank motion bases model. We provide an in-depth analysis of the number of trajectories of our method and baselines from several of these paradigms in~\cref{sec:Discussion} to show that we can use a much smaller ($\le 10$) number of bases to model scene motion while matching reconstruction quality.

\subsection{Geometric motion decomposition}
Prior to its adoption in 4DGS reconstruction, shared bases have been explored in non-rigid structure from motion to cluster together tracks, where the number of bases sets the trade-off between expressiveness and regularization ~\cite{bregler2000recovering, torresani2008nonrigid, akhter2010trajectory, tomasi1992shape}. In graphics, skinning decomposition extracts bones and weights from mesh animations through linear blend skinning~\mbox{\cite{le2012smooth, le2014robust}}. James and Twigg~\cite{james2005skinning} find near-rigid bones by mean-shift clustering of triangle rotation sequences, which also sets the number of bones, and fit the weights by least squares. In SoM's motion model, 
each basis acts as a bone with free per-frame transforms and no skeleton, and the blending weights act as skinning weights.
Whereas skinning decomposition takes purely geometric mesh data, we operate on monocular input RGB videos, which have much more ambiguity and noise. SoM blends the 6D rotation~\cite{zhou2019continuity} and translation of the bases linearly.

\subsection{Video reconstruction motion decomposition}
Early methods fit skinning models on meshes to photo data~\cite{yang2021lasr, yang2022banmo}.
A big breakthrough in the field was combining geometric motion decomposition with powerful 3D reconstruction models such as NeRF~\cite{mildenhall2021nerf} or 3DGS~\cite{kerbl20233d}.
A competitive approach for reconstructing monocular dynamic scenes is low-rank global motion bases, popularized by Shape of Motion (SoM)~\cite{wang2025shape}, which continues to be used in recent literature~\cite{kratimenos2024dynmf, liang2025himor, zhou2026motionscale, guo2026uncertainty}. 
SoM models scene motion with a small set of $B$ shared SE(3) \textit{motion bases} $\mathbf{T}^{(b)}_{c \to t}$ that vary with time; at time $t$ the center $\boldsymbol{\mu}_g(t)$ and rotation $\mathbf{R}_g(t)$ of Gaussian $g$ are computed as a weighted sum of these bases, relative to a canonical frame $t_c$ chosen as the frame with the most visible tracks.
The blending weights $w^{(b)}_g$, which are constant in time, define each Gaussian's association to each basis and are optimized per Gaussian alongside the bases themselves.
SoM initializes the bases by $k$-means clustering of 3D track velocities followed by weighted Procrustes alignment, uses $B=10$ in all experiments, and reports that SE(3) bases track better than translational bases and per-Gaussian translational motion. We show that test-view quality saturates after a few SoM bases, and rather than changing the photometric training pipeline and increasing the number of bases, a better, scene-dependent initialization on track residual can achieve on-par or better results with fewer bases.

\subsection{Why not Feedforward Reconstruction?}

Recently, there has been widespread success of feedforward models trained on large datasets that skip per-video optimization, trading generality for speed. These models are able to jointly infer geometry, cameras, and/or scene correspondence from input images or videos~\cite{wang2026vggt, karhade2026any4d, zhang2026efficiently}. Some works use a feedforward model to regress 4D Gaussians directly~\cite{lin2026movies, ma20264d}. Although the feedforward approach is a promising direction, its outputs still have a high memory footprint as they store the motion of each Gaussian individually. Furthermore, feedforward models cannot be applied to scenes not seen in their training data. Our method focuses on improving the efficiency of using a low-rank representation of motion that is specifically tailored to each scene to compactly reconstruct it.

%% file: sec/4_method.tex
\section{Method}
\label{sec:method}

In this section we describe our method, MoMo, which takes a single RGB video and prepares the starting point of the reconstruction.
We first present preliminaries on 3DGS and Shape of Motion, which we build on, and then introduce our adaptive track-fitting algorithm.

\subsection{Preliminaries: 3D Gaussian Splatting and Motion Bases}
\label{sec:prelim}

The scene is represented with 3D Gaussian Splatting (3DGS)~\cite{kerbl20233d}.
Each Gaussian $g$ is a soft ellipsoid, with a center $\boldsymbol{\mu}_g$, a rotation $\mathbf{R}_g$, and a scale $\mathbf{s}_g$ along each of its three axes.
These set its covariance, $\boldsymbol{\Sigma}_g = \mathbf{R}_g \mathbf{S}_g \mathbf{S}_g^\top \mathbf{R}_g^\top$ with $\mathbf{S}_g = \operatorname{diag}(\mathbf{s}_g)$.
It also has an opacity $o_g$, how solid it is, and a color $\mathbf{c}_g$.
Projecting the Gaussians, sorting them front to back, and compositing them forms a camera image. The color at a pixel $\mathbf{p}$ is
\begin{equation}
  \mathbf{C}(\mathbf{p}) = \sum_{i} \mathbf{c}_i\, \alpha_i \prod_{j<i} (1 - \alpha_j) ,
  \label{eq:3dgs}
\end{equation}
where $\alpha_i$ is the opacity of Gaussian $i$ times its footprint at $\mathbf{p}$.
This compositing is differentiable.
The mismatch between rendered and observed colors is the photometric loss, the training our starting point is handed to, and we do not change it.

Typically, points in a video move together as a collection of rigid bodies and can be described by a rotation and a translation, so the motion takes far fewer parameters than a separate trajectory for each point.
The same assumption regularizes how the points may move in 3D, instead of leaving each point free, and it is the idea Shape of Motion (SoM)~\cite{wang2025shape} is built on.
SoM lets the moving Gaussians share $B$ such motions, called \emph{motion bases}: basis $b$ is the rigid transform $\mathbf{T}^{(b)}_{c\to t}$ from a reference frame, the \emph{canonical} frame $t_c$, to each frame $t$.
A foreground Gaussian stores its center $\boldsymbol{\mu}_g$ there and a weight on each basis.
These weights, the \emph{motion coefficients}, are a softmax of free numbers $\mathbf{l}_g$, the \emph{logits}, so they are positive and sum to one, $\mathbf{w}_g = \operatorname{softmax}(\mathbf{l}_g)$.
The center of Gaussian $g$ at time $t$ is those weights applied to the bases,
\begin{equation}
  \boldsymbol{\mu}_g(t) = \Big(\sum_{b=1}^{B} w^{(b)}_g\, \mathbf{T}^{(b)}_{c\to t}\Big)\, \boldsymbol{\mu}_g .
  \label{eq:blend}
\end{equation}
Rotations use the same weights.
A rotation matrix cannot be averaged directly, so the blend is done in a 6-dimensional form that can~\cite{zhou2019continuity} and then converted back to a rotation matrix.
The static background is reconstructed on its own and is not moved by the bases.
MoMo keeps this model.
It chooses the bases and the motion coefficients that the photometric training starts from.

\paragraph{SoM's bases initialization.}
SoM picks a default number of bases, $B$, for every input scene, and builds them all at once from estimated 3D tracks, the paths of points through the video~\cite{wang2025shape}.
$k$-means groups the tracks into $B$ groups of similar velocity, each group is fit by a Procrustes alignment~\cite{umeyama1991least}, the rigid transform that best superimposes the group's positions at time $t$ on the canonical frame, and the bases and motion coefficients are then refined together.
The objective is an $\ell_1$ distance between $\boldsymbol{\mu}_g(t)$ and the track, weighted by how reliably the point was followed.
Further terms keep an uncertain depth from being trusted, push each Gaussian toward few bases, and discourage sudden motion, including along the camera's viewing direction, which one camera measures least well.
One fit updates every basis, every motion coefficient, and the canonical centers, for 1000 iterations of Adam~\cite{kingma2015adam} with an exponentially decaying learning rate.

\subsection{Incremental Motion Modelling}
\input{fig/method_insets}
\label{sec:split-init}

SoM picks $B$ in advance, the same number for every video, and fits every basis and every motion coefficient at once.
A fixed count, while convenient, can be a poor match to the input videos, as videos differ in how diverse their motion is.
The joint fit is also a highly unconstrained non-linear problem over the bases and the motion coefficients that connect every Gaussian to them, and nothing in it asks a new basis to explain only the motion the other bases cannot.
This motivates our track-fitting approach, described below.

\paragraph{Overview.}
We draw on the densification step of 3DGS~\cite{kerbl20233d}, which adds Gaussians where the current set falls short, and densify the motion bases on the tracks before photometric training.
A new basis is added only for a mode of motion the bases so far have missed, and it is initialized to capture that mode.
The first basis is fit to all of the tracks, to capture the average motion of the scene.
Each later basis is split from one we already have: it starts as that basis, then takes the part of the motion that basis still gets wrong.
Adding a piece where the model fits worst, instead of refitting every piece from scratch, is the greedy step of split-and-merge expectation maximization~\cite{ueda2000smem}.

We stop when another basis barely reduces this leftover motion, and then fit every basis and every motion coefficient together one last time.
Each fitting iteration uses the $K$ bases found so far and adds one basis, from $K = 1$ up to $B^*$, the number of bases for this video.
During the growth, the sum in \cref{eq:blend} runs over those $K \le B^*$ bases.

\paragraph{Tracks.}
Following Shape of Motion~\cite{wang2025shape}, we use 3D tracks as the starting point for the motion bases and the motion coefficients, and we keep Procrustes alignment as the way to fit a rigid motion to a set of positions.
Unlike SoM, we do not introduce every basis in one joint step, but our fits minimize the same objective.
The 3D tracks come from 2D tracks of TAPIR~\cite{doersch2023tapir}, a pretrained tracker, lifted with a monocular depth model~\cite{depthanything} and the camera pose.
This gives the position $\mathbf{p}_g(t)$ the Gaussian should occupy at time $t$.
Getting 3D tracks is an ill-defined problem, with ambiguities in depth and motion.
The methods available now, including this lift, are not perfect, so the tracks are very noisy.
TAPIR also returns a visibility $v_g(t)$, whether the point is seen in that frame, and a confidence $c_g(t)$, how sure the tracker is.
Their product, the reliability $\rho_g(t) = v_g(t)\, c_g(t)$, weights the $\ell_1$ distance when the bases are fit.
A track marked not visible still pulls the projection of the Gaussian toward its image position, without trusting its depth.
The canonical frame $t_c$ is the frame in which the most tracks are visible.
We treat the tracks as the target motion.
Because they are noisy, grouping them into bases is a robust fitting problem that needs care.

\methodinset{\insettrack}
\paragraph{Per-track error.}
3DGS adds Gaussians where the photometric loss is most sensitive to the centers.
We define a similar metric for the fit to the tracks.
After a fitting iteration, with the $K \le B^*$ bases found so far, the residual of track $g$ is $\mathbf{r}_g(t) = \boldsymbol{\mu}_g(t) - \mathbf{p}_g(t)$.
A constant offset is not motion error, so we subtract the reliability-weighted average of the residual,
\begin{equation}
  \bar{\mathbf{r}}_g(t) = \mathbf{r}_g(t) - \frac{\sum_s \rho_g(s)\, \mathbf{r}_g(s)}{\sum_s \rho_g(s)} .
  \label{eq:residual}
\end{equation}
The track error sums the squared length of what remains,
\begin{equation}
  \varepsilon_g = \sum_t \rho_g(t)\, \big\lVert \bar{\mathbf{r}}_g(t) \big\rVert_2{^2} , \qquad
  \bar\varepsilon_g = \varepsilon_g \Big/ \sum_t \rho_g(t) .
  \label{eq:track-error}
\end{equation}
$\varepsilon_g$ is what we add across tracks.
$\bar\varepsilon_g$ divides by the total reliability, so a long track is comparable to a short one.
\WFclear

\methodinset[8]{\raisebox{0pt}[\dimexpr\height+13.5pt\relax]{\insetbasis}}
\paragraph{Basis error.}
A basis is charged only for the tracks that use it.
Its error weights each track error by the motion coefficient $w^{(b)}_g$ of track $g$ on basis $b$,
\begin{equation}
  S^{(b)} = \sum_g w^{(b)}_g\, \varepsilon_g ,
  \label{eq:basis-error}
\end{equation}
the same weights as in \cref{eq:blend}.
A track with no weight on $b$ adds nothing, and a track on several bases splits its error in that proportion.
Before the sum we drop the top 10\% of tracks by $\varepsilon_g$, so a few bad tracks cannot decide which basis looks worst.
A large $S^{(b)}$ is a basis we consider splitting.
\WFclear

\paragraph{Choosing a split.}
We try the three bases with the largest $S^{(b)}$.
We found empirically that the largest score can be unstructured noise, while another of the three may hold one motion a single new basis can carry.
The \emph{members} $\mathcal{M}_b$ of basis $b$ are the Gaussians whose largest motion coefficient is on $b$.
We do not fit the new basis to members the basis already explains, since they would pull it back toward the motion it has.
We use only the \emph{poorly fitted members}, the worse half of $\mathcal{M}_b$, those whose $\bar\varepsilon_g$ is at least the median.

\methodinset{\insetsplit}
That half can still mix motions, for example a hand and its fingers, and one basis fitted to all of it would follow their average.
We separate them by the pattern of the residual over time, not by its size.
Each weighted residual $(\rho_g(t)\,\bar{\mathbf{r}}_g(t))_t$ is scaled to unit length, and PCA keeps the $D$ directions of its shape that vary most, which limits the effect of an outlier frame.
We set $D = 8$ in our experiments. An ablation is shown in~\cref{tab:ablation}. Two groups are enough, because the split adds one basis.
Each track is a point in those $D$ directions, and 2-means groups the points into two.
It starts from one center on each side of the first principal direction, the direction along which the residuals differ most, and then moves the centers.
The \emph{movers} $\mathcal{G}_b$ are the group with the larger error.
The new basis is fit to the movers alone, and the other group keeps the motion of the basis being split.
\WFclear

\methodinset{\insetinit}
\paragraph{Initializing the new basis.}
For each of the three bases we build a candidate on its movers.
The basis being split is the \emph{parent}.
The candidate, the \emph{clone}, starts as a copy of the parent and is then composed with a rigid correction for the motion the parent missed.
The correction is a weighted Procrustes alignment of the movers.
It matches their positions to their tracks, each shifted by the offset that \cref{eq:residual} removed and counted in proportion to $\rho_g(t)$, so the clone is asked for the residual $\varepsilon_g$ measures rather than a constant bias.
A clone that is only a copy of the parent is a worse start.
The candidate is then fit with the objective in \cref{sec:prelim}, updating every basis, not only the clone, so the other bases can adapt to the new correction.\par  
\WFclear

\input{fig/coef_comparison}
\input{fig/avg_blending_weight_real}
\paragraph{Choosing the candidate.}
This step decides which of the three candidates to keep.
The \emph{gain} is how much the movers' error drops,
\begin{equation}
  \Delta_b = \sum_{g \in \mathcal{G}_b} \big( \varepsilon_g - \varepsilon'_g \big) ,
  \label{eq:gain}
\end{equation}
where $\varepsilon'_g$ is the track error of \cref{eq:track-error} once the clone has corrected $g$.
We keep the candidate with the largest gain and discard the other two.
Its members then share the parent's motion coefficient with the clone by a logistic step, from zero to one, of how much lower their error is under the clone.
The two shares add up to the parent's coefficient; a member that both explain equally well is shared evenly.
Every other Gaussian keeps its logits and receives a near-zero motion coefficient on the clone, so tracks the new basis was not fit to do not move and the loss does not jump.

\input{fig/stop_inset}
\paragraph{Stopping criterion.}
\label{sec:tau}
Which basis to split, and which candidate to keep, are already decided.
How many bases to stop at is a separate question, because each new basis adds parameters.
After each accepted fit we measure the track error of the whole scene,
\begin{equation}
  E_K = \frac{\sum_g \sum_t \rho_g(t)\, \lVert \mathbf{r}_g(t) \rVert_2}{\sum_g \sum_t \rho_g(t)} ,
  \label{eq:scene-error}
\end{equation}
where $K$ is the number of bases in that iteration.
$S^{(b)}$ is the mean-removed error of one basis, while $E_K$ averages the raw residual over every track.
Growth stops at the first added basis with $1 - E_K / E_{K-1} < \tau$, and that $K$ is $B^*$ for the video.
We use $\tau = 0.05$ in every experiment.
The ratio, rather than a bound on $E_K$ itself, is comparable across scenes of different size and track length, and past that point a new basis only fits noise.
We then run the fitting objective for 1000 iterations at a tenth of the learning rate.

\WFclear

%% file: fig/method_insets.tex
\usetikzlibrary{patterns}
\newcommand{\methodinset}[2][0]{\setbox0\hbox{#2}\edef\minl{\ifnum#1=0 \the\numexpr(\ht0+\dp0+65536+\baselineskip/2-1)/\baselineskip\relax\else#1\fi}%
  \begin{wrapfigure}[\minl]{r}{0pt}\kern-.5\columnsep\raisebox{0pt}[\dimexpr\height-\intextsep-6.6pt+1.4ex\relax]{\box0}\kern.5\columnsep\end{wrapfigure}}
\tikzset{apb/.style={fill=b1!30, draw=b1!85!black, line width=0.5pt}, gtl/.style={draw=black, dotted, line width=0.7pt},
  res/.style={-{Stealth[length=3pt]}, line width=0.6pt, draw=ink}}
\newcommand{\apbody}{(0,0.5) .. controls (0.2,0.72) and (0.78,0.7) .. (0.78,0.15) .. controls (0.78,-0.42) and (0.42,-0.72) .. (0.18,-0.62)
  .. controls (0.07,-0.58) and (-0.07,-0.58) .. (-0.18,-0.62) .. controls (-0.42,-0.72) and (-0.78,-0.42) .. (-0.78,0.15)
  .. controls (-0.78,0.7) and (-0.2,0.72) .. (0,0.5) -- cycle}
\newcommand{\apstem}{(-0.045,0.45) -- (-0.04,1.2) -- (0.05,1.2) -- (0.045,0.45) -- cycle}
\newcommand{\apleaf}{(0.04,0.75) .. controls (0.12,1.1) and (0.4,1.22) .. (0.62,1.22) .. controls (0.55,0.95) and (0.34,0.75) .. (0.04,0.75) -- cycle}
\newcommand{\aptop}[2][apb]{\begin{scope}[rotate around={#2:(0,0.5)}]\path[#1] \apstem; \path[#1] \apleaf;
  \coordinate (s#2) at (0.005,1.2); \coordinate (l#2) at (0.62,1.22); \coordinate (m#2) at (0.33,1.0);\end{scope}}
\def\apwrong{30}\def\apgt{-14}
\newcommand{\insettrackapple}{\begin{tikzpicture}[scale=0.95]
  \path[apb] \apbody; \aptop{\apwrong}\aptop[gtl]{\apgt}
  \draw[res] (l\apgt) -- (l\apwrong);
  \node[font=\scriptsize, anchor=south, inner sep=1pt] at ($(l\apwrong)!0.5!(l\apgt)+(0,0.04)$) {$\mathbf{r}_g$};
\end{tikzpicture}}
\newcommand{\insetbasisapple}{\begin{tikzpicture}[scale=0.95]
  \path[apb] \apbody; \aptop{\apwrong}\aptop[gtl]{\apgt}
  \aptop[pattern=north east lines, pattern color=b1!80!black]{\apwrong}
  \node[font=\scriptsize, text=b1!85!black, anchor=west] at (0.62,0.62) {$S^{(1)} > 0$};
\end{tikzpicture}}
\newcommand{\insetinitapple}{\begin{tikzpicture}[scale=0.95]
  \path[apb] \apbody; \aptop[fill=b3!40, draw=b3!60!black, line width=0.5pt]{\apgt}
  \node[font=\scriptsize, text=b1!85!black, anchor=north east, inner sep=1pt] at (-0.5,-0.42) {$\mathbf{T}^{(1)}$};
  \node[font=\scriptsize, text=b3!55!black, anchor=west] at (l\apgt) {$\mathbf{T}^{(2)}$};
\end{tikzpicture}}

\tikzset{trb/.style={fill=b1!30, draw=b1!85!black, line width=0.6pt, line join=round}, trl/.style={fill=b1!8, draw=b1!35, line width=0.6pt, line join=round},
  tw/.style={draw=b1!85!black, line width=1pt, fill=b1!12}, tg/.style={draw=b3!60!black, line width=1pt, fill=b3!25}, tlw/.style={draw=b1!35, line width=1pt, fill=white}}
\def\trRx{0}\def\trRy{0}\def\trRr{0.62}\def\trFx{2.05}\def\trFy{-0.24}\def\trFr{0.38}
\newcommand{\trbody}[1][trb]{\path[#1] (0.62,0.02) -- (0.62,0.8) -- (2.28,0.74) -- (2.5,0.56) -- (2.5,0.16) -- (2.38,0.06) -- cycle;
  \path[#1] (-0.5,0.4) -- (-0.42,1.42) -- (0.62,1.42) -- (0.72,0.4) -- cycle; \path[#1, fill=white] (-0.3,0.85) -- (-0.26,1.3) -- (0.5,1.3) -- (0.56,0.85) -- cycle;
  \path[#1, fill=none, line width=1.4pt, line cap=round] (-0.6,1.48) -- (0.74,1.48) (0.84,0.8) -- (0.84,1.38);
  \path[#1, fill=none, line width=1.3pt] (-0.78,0) arc (180:0:0.78);}
\newcommand{\trwheel}[4][tw]{\path[#1] (#2,#3) circle (#4); \path[#1, fill=none, line width=0.4pt] (#2,#3) circle ({0.55*#4}); \path[#1] (#2,#3) circle (0.05);}
\newcommand{\trwheels}[2][tw]{\trwheel[#1]{\trRx}{\trRy}{\trRr}\trwheel[#2]{\trFx}{\trFy}{\trFr}}
\newcommand{\trspin}[5][ink]{\draw[#1, line width=1pt, -{Stealth[length=4.5pt, width=4pt]}] ([shift={(#2,#3)}]150:{0.75*#4}) arc (150:150-#5:{0.75*#4});}
\newcommand{\insettrack}{\begin{tikzpicture}[scale=1]
  \foreach \y in {0,-2.55} {\fill[black!22] (-0.9,\y-0.64) rectangle (3.05,\y-0.8); \draw[white, line width=0.9pt, dash pattern=on 0.45cm off 0.85cm] (-0.75,\y-0.72) -- (3.05,\y-0.72);}
  \trbody\trwheels{tw}\trspin{\trRx}{\trRy}{\trRr}{80}\trspin{\trFx}{\trFy}{\trFr}{130} \fill[b1!85!black] (\trRx,-0.62) circle (0.09) (\trFx,-0.62) circle (0.09);
  \node[font=\scriptsize, anchor=south west, inner sep=0] (t0) at (1.0,0.9) {$t=0$};
  \draw[ink, line width=1.2pt, -{Stealth[length=5.5pt, width=5pt]}] ($(t0.east)+(0.1,0)$) -- ++(0.8,0);
  \begin{scope}[shift={(0.5,-2.55)}]
    \trbody\trwheels{tw}
    \foreach \x/\y/\r/\a in {\trRx/\trRy/\trRr/190, \trFx/\trFy/\trFr/140} {\draw[gtl] ([shift={(\x,\y)}]270:\r+0.13) arc (270:\a:\r+0.13);
      \fill[b1!85!black] (\x,-0.62) circle (0.09); \draw[ink, line width=0.6pt, fill=white] ([shift={(\x,\y)}]\a:\r) circle (0.09);
      \draw[res] ([shift={(\x,\y)}]\a:\r) -- (\x,-0.62);}
    \node[font=\scriptsize, anchor=east, inner sep=0.5pt] at (-0.84,-0.42) {$\mathbf{r}_g$};
    \node[font=\scriptsize, anchor=south west, inner sep=0] at (1.0,0.9) {$t=5$};
  \end{scope}
\end{tikzpicture}}
\newcommand{\insetbasis}{\begin{tikzpicture}[scale=1]
  \trbody\trwheels{tw} \path[pattern=north east lines, pattern color=b1!80!black] (\trRx,\trRy) circle (\trRr); \path[pattern=north east lines, pattern color=b1!80!black] (\trFx,\trFy) circle (\trFr);
  \node[font=\scriptsize, text=b1!85!black, anchor=south west, align=left, inner sep=0] at (1.0,0.95) {$S^{(1)} > 0$\\from wheels};
  \node[font=\scriptsize, text=b1!85!black, anchor=north, inner sep=0] at (0.86,-1.0) {track error contribution};
  \draw[res, draw=b1!85!black] (0.28,-0.97) -- (0.165,-0.645); \draw[res, draw=b1!85!black] (1.85,-0.97) -- (1.947,-0.65);
\end{tikzpicture}}
\newcommand{\insetsplit}{\begin{tikzpicture}[scale=1]
  \foreach \p in {0,110} \draw[black!45, line width=0.6pt] plot[domain=0:3.2, samples=80, smooth] (\x, {3.0+0.15*sin(\x*330+\p)});
  \foreach \p in {0,110} \draw[b1, line width=0.6pt] plot[domain=0:3.2, samples=40, smooth] (\x, {3.0+0.34*sin(\x*120+\p)});
  \draw[-{Stealth[length=2.5pt]}, line width=0.4pt] (0,2.55) -- (3.35,2.55) node[font=\scriptsize, below left, inner sep=1pt] {$t$};
  \node[font=\scriptsize, anchor=south, inner sep=0] at (1.6,3.38) {track residuals};
  \draw[res] (1.6,2.35) -- node[font=\scriptsize, right, inner sep=0, xshift=2pt] {2-means} (1.6,1.75);
  \begin{scope}[shift={(0.8,0)}]
    \trbody[trl]\trwheels[tlw]{tlw}
    \foreach \a in {0,60,...,300} \fill[b1] ([shift={(\trRx,\trRy)}]\a:\trRr) circle (0.085);
    \foreach \a in {45,135,...,315} \fill[black!45] ([shift={(\trFx,\trFy)}]\a:\trFr) circle (0.085);
    \draw[b1!85!black, dashed, line width=0.5pt] (\trRx,\trRy) circle (0.84);
    \node[font=\scriptsize, text=b1!85!black, anchor=north, inner sep=0] at (\trRx,-0.88) {movers $\mathcal{G}_1$};
  \end{scope}
\end{tikzpicture}}
\newcommand{\insetinit}{\begin{tikzpicture}[scale=1]
  \trbody\trwheels[tg]{tw}\trspin[b3!50!black]{\trRx}{\trRy}{\trRr}{80}\trspin{\trFx}{\trFy}{\trFr}{130}
  \node[font=\scriptsize, text=b1!85!black, anchor=south west, inner sep=0] at (1.0,0.88) {$\mathbf{T}^{(1)}$};
  \node[font=\scriptsize, text=b3!55!black, anchor=east, inner sep=0] at (-0.66,-0.42) {$\mathbf{T}^{(2)}$};
\end{tikzpicture}}

%% file: fig/coef_comparison.tex
\ifdefined\coefcomparisondone \fi\gdef\coefcomparisondone{}%

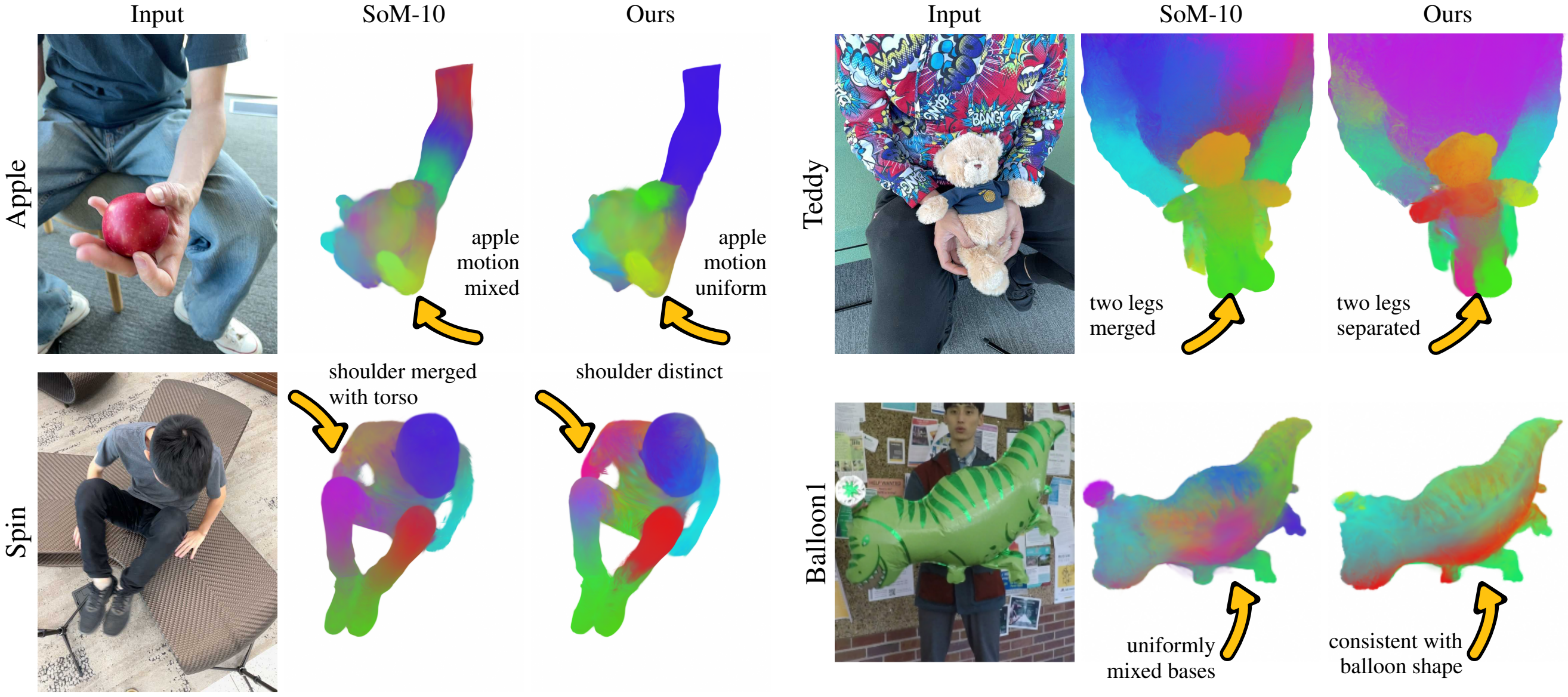
\begin{figure*}[t]
  \centering
  \definecolor{cartoonyellow}{HTML}{FFC20E}
  \newcommand{\coefimg}[1]{\includegraphics[width=0.152\linewidth]{img/#1}}
  \newcommand{\coefgrp}[8]{\coefimg{coef_#1_input} & \coefarr{coef_#1_som10_hsvmatch}{#2}{#3}{#4}{\node[arrlab, #5] {#6};}
    & \coefarr{coef_#1_ours_hsvmatch}{#2}{#3}{#4}{\node[arrlab, #7] {#8};}}
  \tikzset{arrlab/.style={font=\scriptsize, inner sep=1.2pt, fill=white, fill opacity=0.85, text opacity=1, rounded corners=1.5pt}}
  \newcommand{\coefarr}[5]{\begin{tikzpicture}[baseline=(im.south)]
    \node[inner sep=0, anchor=south west] (im) at (0,0) {\coefimg{#1}}; \useasboundingbox (im.south west) rectangle (im.north east);
    \begin{scope}[x={(im.south east)}, y={(im.north west)}]
      \draw[black, line width=4.8pt, line cap=round, -{Triangle[length=10.5pt, width=13pt, round]}] (#2) to[bend #4=28] (#3);
      \draw[cartoonyellow, line width=2.8pt, line cap=round, shorten >=1.7pt, -{Triangle[length=7.5pt, width=9pt, round]}] (#2) to[bend #4=28] (#3);
      #5
    \end{scope}\end{tikzpicture}}
  \newcommand{\coeflab}{\footnotesize Input & \footnotesize SoM-10 & \footnotesize Ours}
  \setlength{\tabcolsep}{1pt}
  \newcommand{\coefname}[1]{\rotatebox{90}{\makebox[0.2027\linewidth][c]{\small #1}}}
  \begin{tabular}{@{}c@{\hspace{2pt}}ccc@{\hspace{10pt}}c@{\hspace{2pt}}ccc@{}}
    & \coeflab & & \coeflab \\
    \coefname{Apple} & \coefgrp{apple_s44_f0}{0.80,0.05}{0.56,0.18}{left}{at={(1.0,0.17)}, anchor=south east, align=right}{apple\\motion\\mixed}
      {at={(1.0,0.17)}, anchor=south east, align=right}{apple\\motion\\uniform}
    & \coefname{Teddy} & \coefgrp{teddy_s43_f0}{0.45,0.02}{0.625,0.19}{right}{at={(0.02,0.03)}, anchor=south west, align=left}{two legs\\merged}
      {at={(0.02,0.03)}, anchor=south west, align=left}{two legs\\separated} \\[2pt]
    \coefname{Spin} & \coefgrp{spin_s42_f270}{0.05,0.92}{0.205,0.745}{left}{at={(0.17,1)}, yshift=4pt, anchor=north west, align=left}{shoulder merged\\with torso}
      {at={(0.17,1)}, yshift=4pt, anchor=north west}{shoulder distinct}
    & \coefname{Balloon1} & \coefgrp{Balloon1crop_s43_f0}{0.61,0.12}{0.635,0.345}{right}{at={(0.58,0.03)}, anchor=south east, align=right}{uniformly\\mixed bases}
      {at={(0.58,0.03)}, anchor=south east, align=right}{consistent with\\balloon shape} \\
  \end{tabular}
  \caption{\textbf{Motion coefficients} -- SoM-10 blends many bases across each moving object, while MoMo gives each rigid part its own basis.
    Each colour is one basis; the colours of the two methods are paired by Hungarian matching of their coefficients.}
  \label{fig:coef-comparison}
\end{figure*}

%% file: fig/avg_blending_weight_real.tex
\ifdefined\avgweightdone \fi\gdef\avgweightdone{}%

\begin{figure}[t]
  \centering
  \begin{subfigure}{0.495\linewidth}\includegraphics[width=\linewidth]{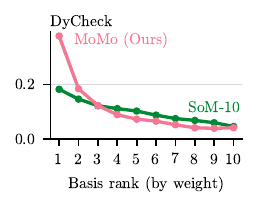}\phantomsubcaption\label{fig:avg-weight-dycheck}\end{subfigure}\hfill
  \begin{subfigure}{0.495\linewidth}\includegraphics[width=\linewidth]{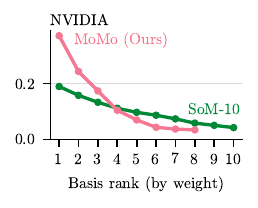}\phantomsubcaption\label{fig:avg-weight-nvidia}\end{subfigure}
  \caption{\textbf{Weight of each basis} -- MoMo puts most of the motion on a few bases, while SoM-10 spreads it nearly evenly over its ten.
    Average motion coefficient of each basis on DyCheck (left) and NVIDIA (right), sorted in decreasing order for SoM.}
  \label{fig:avg-weight-real}
\end{figure}

%% file: fig/stop_inset.tex
\methodinset{\begin{tikzpicture}
\begin{axis}[scale only axis, width=3.9cm, height=3.2cm, ybar, bar width=0.48cm,
  xmin=1.4, xmax=5.6, ymin=0, ymax=40, xtick={2,...,5}, ytick=\empty, tick label style={font=\scriptsize, inner sep=1pt},
  xlabel={$K$}, ylabel={$1 - E_K / E_{K-1}$}, label style={font=\scriptsize, inner sep=0}, xlabel style={yshift=4pt},
  ylabel style={yshift=-2pt}, axis lines=left, clip=false]
  \addplot[fill=b2, draw=none, bar shift=0pt] coordinates {(2,34.9)}; \addplot[fill=b3, draw=none, bar shift=0pt] coordinates {(3,11.0)};
  \addplot[fill=b4, draw=none, bar shift=0pt] coordinates {(4,5.6)};  \addplot[fill=b5, draw=none, bar shift=0pt] coordinates {(5,2.4)};
  \node[font=\scriptsize, anchor=south, inner sep=0.5pt] at (axis cs:2,34.9) {$35\%$}; \node[font=\scriptsize, anchor=south, inner sep=0.5pt] at (axis cs:3,11.0) {$11\%$};
  \node[font=\scriptsize, anchor=south, inner sep=0.5pt] at (axis cs:4,7.4) {$5.6\%$}; \node[font=\scriptsize, anchor=south, text=momo, inner sep=0.5pt] at (axis cs:5,7.4) {$2.4\%$};
  \draw[momo, dashed, line width=0.6pt] (axis cs:1.5,5) -- (axis cs:5.6,5) node[right, font=\scriptsize, text=momo, inner sep=0, xshift=1pt] {$\tau$};
  \node[font=\scriptsize, text=momo, anchor=south, inner sep=0] at (axis cs:5,23) {stop};
  \draw[momo, -{Stealth[length=3pt]}, line width=0.5pt] (axis cs:5,23) -- (axis cs:5,15);
\end{axis}
\end{tikzpicture}}

%% file: sec/5_results.tex
\section{Experiments}
\label{sec:experiments}

We implemented MoMo in PyTorch and ran the following experiments on an NVIDIA H100 80GB GPU.

\subsection{Experimental Setup}
\label{sec:setup}

\paragraph{Datasets.}
We use two standard benchmarks of monocular dynamic novel view synthesis, where a model is trained on one video and rendered from cameras it has not seen.

DyCheck~\cite{gao2022dynamic} has 14 casual videos filmed with a hand-held phone, and 7 of them come with held-out test cameras.
Following SoM~\cite{wang2025shape}, we evaluate on 5 of these 7 (apple, block, paper-windmill, spin and teddy) because the other two have inaccurate cameras.
NVIDIA Dynamic Scenes~\cite{yoon2020novel} has 7 scenes filmed by a rig of static cameras; one camera gives the training video and the others are held out.
NVIDIA is the easier of the two: its training camera is static and its test cameras are close to it, while in DyCheck the training camera moves and the test cameras are far from it.

\input{fig/nvs_comparison}

\input{fig/tab_eps_sweep}
\input{fig/tab_ablation}

\paragraph{Baselines.}
The baselines cover the main ways of modelling motion, from a trajectory per Gaussian to a few shared bases.
Gaussian Marbles~\cite{stearns2024dynamic} gives each Gaussian its own trajectory.
MoSca~\cite{lei2025mosca} moves the Gaussians with a scaffold of nodes, each with its own pose in every frame.
MotionScale~\cite{zhou2026motionscale} and HiMoR~\cite{liang2025himor} use motion bases organised in a hierarchy, coarse bases refined by finer ones.
SoM~\cite{wang2025shape} is the model MoMo builds on.
We run it with its default 10 bases (SoM-10), and with the number of bases MoMo chooses for each scene (SoM, our $B$), so the two differ only in how the bases are built.

\paragraph{Metrics.}
We measure novel view quality with PSNR, SSIM~\cite{wang2004image} and LPIPS~\cite{zhang2018unreasonable} on the pixels that the training video also observes, using covisibility masks~\cite{gao2022dynamic}.
For the cost of the motion model, \#Traj. counts the trajectories over the $T$ frames that the model stores (bases, nodes, or one path per Gaussian), and \#Params the parameters that model the foreground motion.
We also report the size on disk, the peak GPU memory while rendering, and the rendering speed in frames per second (FPS). The size on disk and the GPU memory are measured on the foreground only, and FPS on the full scene.

\paragraph{Implementation details.}
MoMo replaces only SoM's initialization of the bases, and the photometric training that follows is SoM's, unchanged.
We use $\tau = 0.05$ for every scene.
Fitting the bases takes 5.7 minutes per DyCheck scene and 1.6 minutes per NVIDIA scene on average, 10 to 20 times less than the photometric training, so it adds little to the total training time.
We evaluate DyCheck at its full resolution, 720$\times$960, and measure the efficiency of every method on one NVIDIA H100 80GB GPU.
The quality numbers of SoM and of MoMo are the mean of three runs per scene, and efficiency is measured on one run.

\subsection{Motion bases}
\label{sec:bases}

MoMo chooses between 5 and 10 bases on the DyCheck scenes and between 4 and 8 on NVIDIA, 8.1 and 6.0 on average, so the count follows the scene.

\paragraph{Spatial distribution.}
\Cref{fig:coef-comparison} gives each basis a colour and renders the motion coefficients of every Gaussian with the gsplat rasterizer~\cite{ye2025gsplat}, so a Gaussian takes the colour of the bases it follows.
To compare the two methods, each of our bases takes the colour of the SoM basis whose coefficients match it best.
The coefficients of SoM-10 change gradually across each moving object, so neighbouring Gaussians blend many bases.
MoMo gives each approximately rigid part its own basis: the hand and the apple follow different bases, and so do the two legs of the teddy.
In spin, the shoulder of the person is one basis, and in Balloon1 the basis boundary follows the shape of the balloon.
These are the parts a new basis is fit to, because each split corrects the tracks that the current bases explain worst (\cref{sec:split-init}).

\paragraph{Spatial dominance.}
\Cref{fig:avg-weight-real} shows how much of the motion each basis carries.
MoMo concentrates the motion on a few bases: its strongest basis carries 0.35 of the weight on DyCheck and 0.37 on NVIDIA.
That is about twice the 0.18 and 0.19 of SoM-10, whose weight is spread nearly evenly over its ten bases.
Evenly spread weight means that no basis of SoM-10 stands for one moving part, and each Gaussian blends many of them, as in \cref{fig:coef-comparison}.
In MoMo a few bases carry the main motions and the later ones correct smaller parts, so fewer bases can be enough.
Each curve is the motion coefficient of a basis averaged over the moving Gaussians and then over the scenes.
The bases of SoM have no natural order, so they are sorted by weight in each scene; a point of our curve averages only the scenes with at least that many bases.

\subsection{View synthesis and efficiency}
\label{sec:nvs}\label{sec:Discussion}

\paragraph{Quantitative analysis -- \Cref{fig:nvs}.}
MoMo matches the quality of SoM-10 with fewer bases.
On DyCheck it is within 0.02\,dB of SoM-10, 16.79 against 16.81\,dB, and has the best SSIM and LPIPS of all methods.
MoSca has a higher PSNR, 17.16\,dB, but a much worse LPIPS, 0.502 against 0.387, and stores eight times as many motion parameters.
On NVIDIA, MoMo is within 0.02\,dB of SoM-10, 23.38 against 23.40\,dB, and above every other baseline.

The motion of SoM and of MoMo takes $BG + 9BT$ parameters: a coefficient per basis for each of the $G$ moving Gaussians, and a rotation and a translation, 9 numbers, per basis in each of the $T$ frames.
Both terms grow with $B$, so fewer bases mean fewer parameters.
MoMo stores 1.43M motion parameters on DyCheck against 1.81M for SoM-10, 21\% fewer, and 0.43M against 0.67M on NVIDIA, 36\% fewer.
The difference in the relative drop is due to MoMo having fewer Gaussians, as well as fewer bases. It stores the fewest motion parameters of all methods, has the smallest model on disk, and renders fastest on both datasets.
Storing many more trajectories, from 598 for HiMoR to over a million for Gaussian Marbles, does not give better views.
Of these, only MoSca and Gaussian Marbles reach a higher PSNR, on DyCheck only, and both with a worse LPIPS.

SoM given our number of bases scores as well as SoM-10, 16.79 and 23.37\,dB.
The bases of SoM-10 beyond our count therefore add parameters but not quality.
SoM sets this number by hand, and it differs between scenes: ours range from 4 to 10.
MoMo finds it for each scene from the 3D tracks, before the photometric training.

\paragraph{Qualitative analysis.}
The held-out camera of spin is far from the training camera.
Gaussian Marbles renders the person with holes, and MotionScale leaves floaters around the arm.
SoM-10 and MoMo render the person in the same pose, and the arm on the left has fewer colour artifacts with MoMo.
MoMo does so with 9 bases, against 10 for SoM and from hundreds to hundreds of thousands of trajectories for the other methods. We show one scene here to demonstrate that our novel view quality matches that of methods that have orders of magnitude more trajectories. 

\subsection{Ablations}
\label{sec:ablations}

\paragraph{Stopping cutoff -- \Cref{tab:eps-sweep}.}
The cutoff $\tau$ decides when growth stops (\cref{sec:tau}).
A small $\tau$ adds many more bases, 20 and 16 at $\tau = 0.001$, without better views, while $\tau = 0.5$ stops at about 2 bases and loses quality.
We use $\tau = 0.05$, which gives a good balance of metrics on both datasets.

\paragraph{Design choices -- \Cref{tab:ablation}.}
Gauss--Newton refits leave smaller residuals after the first bases, so growth stops earlier and quality drops on NVIDIA.
Removing PCA, the Procrustes start of the clone, or the logistic sharing of the coefficients each lowers PSNR on one or both datasets.

%% file: fig/nvs_comparison.tex
\begin{table*}[t]
  \centering
  \newcommand{\rgbimg}[1]{\includegraphics[width=0.121\linewidth]{img/rgb_spin_#1}}
  \newcommand{\rgbtraj}[2]{\begin{tikzpicture}[baseline=(im.south)]
    \node[inner sep=0, anchor=south west] (im) at (0,0) {\rgbimg{#1}};
    \node[anchor=north east, fill=white, fill opacity=0.85, text opacity=1, rounded corners=1.5pt, inner sep=1.5pt, font=\scriptsize]
      at ($(im.north east)+(-0.05,-0.05)$) {#2};\end{tikzpicture}}
\setlength{\tabcolsep}{1pt}
  \begin{tabular}{@{}c@{\hspace{3pt}}ccccccc@{}}
    \rgbimg{0_00270_train.jpg} & \rgbimg{2_00270_gt} & \rgbtraj{2_00270_momo}{\textbf{9}} & \rgbtraj{2_00270_som10}{10} &
      \rgbtraj{2_00270_himor}{635} & \rgbtraj{2_00270_motionscale}{1,519} & \rgbtraj{2_00270_mosca}{7,936} &
      \rgbtraj{2_00270_gm}{733,937} \\
    \footnotesize Training view & \footnotesize GT (held-out) & \footnotesize Ours & \footnotesize SoM-10 & \footnotesize HiMoR &
      \footnotesize MotionScale & \footnotesize MoSca & \footnotesize Gaussian Marbles \\
  \end{tabular}

  \vspace{6pt}
  \small
  \setlength{\tabcolsep}{5pt}
    \begin{tabular}{@{}lccccccccc@{}}
    \toprule
     & \multicolumn{3}{c}{Novel view synthesis} & \multicolumn{5}{c}{Efficiency} \\
    \cmidrule(lr){2-4} \cmidrule(l){5-9}
    Method & PSNR\,$\uparrow$ & SSIM\,$\uparrow$ & LPIPS\,$\downarrow$ & \#Traj. & \#Params\,$\downarrow$ & Disk (MB)\,$\downarrow$ & GPU mem. (GB)\,$\downarrow$ & FPS\,$\uparrow$ \\
    \midrule
    \multicolumn{9}{@{}l}{\textit{DyCheck}~\cite{gao2022dynamic}} \\
    Gaussian Marbles~\cite{stearns2024dynamic} & \cellcolor[rgb]{1.000,0.752,0.672}17.00$^\dagger$ & -- & \cellcolor[rgb]{1.000,0.833,0.643}0.428$^\dagger$ & 1,163,449 & 109.02M & 1030.2 & 3.23 & 72 \\
    MoSca~\cite{lei2025mosca} & \cellcolor[rgb]{1.000,0.700,0.700}\textbf{17.16} & \cellcolor[rgb]{0.998,0.994,0.859}0.569 & \cellcolor[rgb]{1.000,1.000,1.000}0.502 & 3,261 & 11.59M & 152.0 & 1.14 & 68 \\
    MotionScale~\cite{zhou2026motionscale} & \cellcolor[rgb]{0.999,0.967,0.741}16.39 & \cellcolor[rgb]{1.000,0.822,0.645}0.611 & \cellcolor[rgb]{1.000,0.789,0.655}0.415 & 1,395 & 7.63M & 52.8 & \textbf{0.17} & 381 \\
    HiMoR~\cite{liang2025himor} & \cellcolor[rgb]{1.000,1.000,1.000}16.04 & \cellcolor[rgb]{1.000,1.000,1.000}0.554 & \cellcolor[rgb]{1.000,0.894,0.649}0.445 & 636 & 2.43M & 52.0 & 0.20 & 240 \\
    Shape of Motion~\cite{wang2025shape}, $B=10$ & \cellcolor[rgb]{1.000,0.816,0.646}16.81 & \cellcolor[rgb]{1.000,0.704,0.698}0.638 & \cellcolor[rgb]{1.000,0.706,0.696}0.389 & 10 & 1.81M & 38.8 & 0.18 & 396 \\
    Shape of Motion, our $B$ & \cellcolor[rgb]{1.000,0.823,0.645}16.79 & \cellcolor[rgb]{1.000,0.704,0.698}0.638 & \cellcolor[rgb]{1.000,0.709,0.695}0.390 & -- & -- & -- & -- & -- \\
    \midrule
    Ours & \cellcolor[rgb]{1.000,0.823,0.645}16.79 & \cellcolor[rgb]{1.000,0.700,0.700}\textbf{0.639} & \cellcolor[rgb]{1.000,0.700,0.700}\textbf{0.387} & \textbf{8.1} & \textbf{1.43M} & \textbf{36.5} & \textbf{0.17} & \textbf{399} \\
    \midrule
    \multicolumn{9}{@{}l}{\textit{NVIDIA Dynamic Scenes}~\cite{yoon2020novel}} \\
    Gaussian Marbles~\cite{stearns2024dynamic} & \cellcolor[rgb]{0.998,0.999,0.922}22.32$^\dagger$ & -- & \cellcolor[rgb]{1.000,0.903,0.653}0.129$^\dagger$ & 166,361 & 28.39M & 551.4 & 1.60 & 87 \\
    MoSca~\cite{lei2025mosca} & \cellcolor[rgb]{1.000,0.891,0.648}22.80 & \cellcolor[rgb]{1.000,0.877,0.643}0.716 & \cellcolor[rgb]{1.000,0.821,0.645}0.118 & 8,795 & 10.49M & 183.1 & 1.20 & 90 \\
    MotionScale~\cite{zhou2026motionscale} & \cellcolor[rgb]{1.000,1.000,1.000}22.20 & \cellcolor[rgb]{1.000,1.000,1.000}0.678 & \cellcolor[rgb]{1.000,1.000,1.000}0.155 & 1,475 & 4.79M & 59.7 & 0.20 & 267 \\
    HiMoR~\cite{liang2025himor} & \cellcolor[rgb]{1.000,0.715,0.692}23.35 & \cellcolor[rgb]{1.000,0.705,0.697}0.748 & \cellcolor[rgb]{1.000,0.706,0.696}0.101 & 598 & 0.89M & 13.8 & \textbf{0.07} & 274 \\
    Shape of Motion~\cite{wang2025shape}, $B=10$ & \cellcolor[rgb]{1.000,0.700,0.700}\textbf{23.40} & \cellcolor[rgb]{1.000,0.700,0.700}\textbf{0.749} & \cellcolor[rgb]{1.000,0.700,0.700}\textbf{0.100} & 10 & 0.67M & 13.9 & 0.08 & 462 \\
    Shape of Motion, our $B$ & \cellcolor[rgb]{1.000,0.709,0.695}23.37 & \cellcolor[rgb]{1.000,0.705,0.697}0.748 & \cellcolor[rgb]{1.000,0.706,0.696}0.101 & -- & -- & -- & -- & -- \\
    \midrule
    Ours & \cellcolor[rgb]{1.000,0.706,0.696}23.38 & \cellcolor[rgb]{1.000,0.705,0.697}0.748 & \cellcolor[rgb]{1.000,0.713,0.692}0.102 & \textbf{6.0} & \textbf{0.43M} & \textbf{13.1} & 0.08 & \textbf{466} \\
    \bottomrule
  \end{tabular}
  \caption{\textbf{Novel view synthesis and efficiency} -- MoMo matches the quality of Shape of Motion (SoM) with fewer bases, and stores the fewest motion parameters of all methods.
    Top: a held-out view of the DyCheck spin scene, with the number of trajectories each method stores.
    Bottom: rendering quality and efficiency metrics, averaged over each dataset.
    For SoM, we report both its default $B = 10$ and the $B$ our method \protect converged to for each scene.
    $^\dagger$Reported in its paper.}
  \label{fig:nvs}\label{fig:rgb-comparison}\label{tab:sota-nvs}\label{tab:efficiency}
\end{table*}

%% file: fig/tab_eps_sweep.tex
\begin{table}[t]
  \centering
  \footnotesize
  \resizebox{\linewidth}{!}{%
  \begin{tabular}{@{}lcccccccc@{}}
    \toprule
     & \multicolumn{2}{c}{$B$} & \multicolumn{2}{c}{PSNR\,$\uparrow$} & \multicolumn{2}{c}{SSIM\,$\uparrow$} & \multicolumn{2}{c}{LPIPS\,$\downarrow$} \\
    \cmidrule(lr){2-3} \cmidrule(lr){4-5} \cmidrule(lr){6-7} \cmidrule(l){8-9}
    $\tau$ & NVIDIA & DyCheck & NVIDIA & DyCheck & NVIDIA & DyCheck & NVIDIA & DyCheck \\
    \midrule
    0.001 & 16.0 & 20.0 & \cellcolor[rgb]{1.000,0.700,0.700}\textbf{23.39} & \cellcolor[rgb]{1.000,0.830,0.644}16.75 & \cellcolor[rgb]{1.000,0.700,0.700}\textbf{0.749} & \cellcolor[rgb]{1.000,0.823,0.645}0.638 & \cellcolor[rgb]{1.000,0.700,0.700}\textbf{0.100} & \cellcolor[rgb]{1.000,0.700,0.700}\textbf{0.384} \\
    0.005 & 15.4 & 20.0 & \cellcolor[rgb]{1.000,0.728,0.685}23.38 & \cellcolor[rgb]{1.000,0.830,0.644}16.75 & \cellcolor[rgb]{1.000,0.700,0.700}\textbf{0.749} & \cellcolor[rgb]{1.000,0.823,0.645}0.638 & \cellcolor[rgb]{1.000,0.700,0.700}\textbf{0.100} & \cellcolor[rgb]{1.000,0.700,0.700}\textbf{0.384} \\
    0.01 & 13.0 & 18.8 & \cellcolor[rgb]{1.000,0.756,0.670}23.37 & \cellcolor[rgb]{1.000,0.891,0.648}16.72 & \cellcolor[rgb]{1.000,0.773,0.662}0.748 & \cellcolor[rgb]{1.000,0.823,0.645}0.638 & \cellcolor[rgb]{1.000,0.700,0.700}\textbf{0.100} & \cellcolor[rgb]{1.000,0.714,0.692}0.385 \\
    0.05 & 6.0 & 8.1 & \cellcolor[rgb]{1.000,0.728,0.685}23.38 & \cellcolor[rgb]{1.000,0.755,0.671}16.79 & \cellcolor[rgb]{1.000,0.773,0.662}0.748 & \cellcolor[rgb]{1.000,0.700,0.700}\textbf{0.639} & \cellcolor[rgb]{1.000,0.781,0.659}0.102 & \cellcolor[rgb]{1.000,0.744,0.676}0.387 \\
    0.10 & 4.3 & 5.6 & \cellcolor[rgb]{1.000,0.844,0.642}23.34 & \cellcolor[rgb]{1.000,0.700,0.700}\textbf{16.82} & \cellcolor[rgb]{1.000,0.850,0.641}0.747 & \cellcolor[rgb]{1.000,0.823,0.645}0.638 & \cellcolor[rgb]{1.000,0.823,0.645}0.103 & \cellcolor[rgb]{1.000,0.773,0.662}0.389 \\
    0.50 & 2.3 & 2.0 & \cellcolor[rgb]{1.000,1.000,1.000}23.26 & \cellcolor[rgb]{1.000,1.000,1.000}16.62 & \cellcolor[rgb]{1.000,1.000,1.000}0.744 & \cellcolor[rgb]{1.000,1.000,1.000}0.636 & \cellcolor[rgb]{1.000,1.000,1.000}0.109 & \cellcolor[rgb]{1.000,1.000,1.000}0.409 \\
    \bottomrule
  \end{tabular}}
  \caption{\textbf{Stopping cutoff $\tau$} -- below $\tau = 0.1$, more bases bring no gain in quality; at $\tau = 0.5$, too few bases lower it.
    $B$: average number of bases. }
  \label{tab:eps-sweep}
\end{table}

%% file: fig/tab_ablation.tex
\begin{table}[t]
  \centering
  \newcommand{\twol}[2]{\begin{tabular}[c]{@{}l@{}}\rule{0pt}{1.15em}#1\\#2\rule[-0.55em]{0pt}{0pt}\end{tabular}}
  \resizebox{\linewidth}{!}{%
  \begin{tabular}{@{}lcccccc@{}}
    \toprule
     & \multicolumn{3}{c}{DyCheck} & \multicolumn{3}{c}{NVIDIA} \\
    \cmidrule(lr){2-4} \cmidrule(l){5-7}
    Variant & PSNR\,$\uparrow$ & SSIM\,$\uparrow$ & LPIPS\,$\downarrow$ & PSNR\,$\uparrow$ & SSIM\,$\uparrow$ & LPIPS\,$\downarrow$ \\
    \midrule
    Ours (MoMo) & \cellcolor[rgb]{1.000,0.935,0.682}16.79 & \cellcolor[rgb]{1.000,0.700,0.700}\textbf{0.639} & \cellcolor[rgb]{1.000,0.700,0.700}\textbf{0.387} & \cellcolor[rgb]{1.000,0.704,0.698}23.38 & \cellcolor[rgb]{0.998,0.998,0.901}0.748 & \cellcolor[rgb]{0.999,0.960,0.726}0.102 \\
    \midrule
    \twol{Gauss--Newton refits}{instead of Adam} & \cellcolor[rgb]{1.000,0.700,0.700}\textbf{16.82} & \cellcolor[rgb]{1.000,1.000,1.000}0.638 & \cellcolor[rgb]{1.000,1.000,1.000}0.390 & \cellcolor[rgb]{1.000,1.000,1.000}22.45 & \cellcolor[rgb]{1.000,0.700,0.700}\textbf{0.755} & \cellcolor[rgb]{1.000,0.700,0.700}\textbf{0.100} \\
    \twol{2-means}{without PCA} & \cellcolor[rgb]{1.000,0.773,0.662}16.81 & \cellcolor[rgb]{1.000,0.700,0.700}\textbf{0.639} & \cellcolor[rgb]{1.000,0.700,0.700}\textbf{0.387} & \cellcolor[rgb]{1.000,0.700,0.700}\textbf{23.39} & \cellcolor[rgb]{0.998,0.998,0.901}0.748 & \cellcolor[rgb]{1.000,0.823,0.645}0.101 \\
    No Procrustes & \cellcolor[rgb]{1.000,0.700,0.700}\textbf{16.82} & \cellcolor[rgb]{1.000,0.700,0.700}\textbf{0.639} & \cellcolor[rgb]{1.000,0.823,0.645}0.388 & \cellcolor[rgb]{1.000,0.708,0.696}23.37 & \cellcolor[rgb]{0.998,0.998,0.901}0.748 & \cellcolor[rgb]{0.999,0.960,0.726}0.102 \\
    \twol{No logistic}{sharing of weights} & \cellcolor[rgb]{1.000,1.000,1.000}16.77 & \cellcolor[rgb]{1.000,1.000,1.000}0.638 & \cellcolor[rgb]{1.000,0.700,0.700}\textbf{0.387} & \cellcolor[rgb]{1.000,0.704,0.698}23.38 & \cellcolor[rgb]{1.000,1.000,1.000}0.747 & \cellcolor[rgb]{1.000,1.000,1.000}0.103 \\
    \bottomrule
  \end{tabular}}
  \caption{\textbf{Design choices} -- each row changes one part of MoMo.
    }
  \label{tab:ablation}
\end{table}

%% file: sec/6_conclusion_lily.tex
\section{Conclusion}
\label{sec:conclusion}

We presented MoMo, which grows the motion bases of a dynamic scene one at a time on its 3D tracks, so each scene gets its own number of bases and each basis follows an approximately rigid moving part.
MoMo matches the novel view synthesis quality of Shape of Motion with fewer bases, and stores the fewest motion parameters of all the methods we compare.

Since MoMo splits where the track error is largest, a very small moving part may share a basis with its surroundings, and an early greedy split is kept for the rest of the growth.
Both point to natural extensions, such as an error relative to the size of each part, or merging and re-splitting bases.

More broadly, a few bases per scene, each tied to a moving part, are a compact and readable summary of how a scene moves.
Fitted in minutes on large collections of casual videos, they could become training data for priors that predict how scenes move, as MoMaps~\cite{lei2025momaps} does from dense 3D trajectories.
We are excited to see motion bases become a building block for learning motion at scale.

%% file: sec/X_acks.tex
\section{Acknowledgements}

Resources used in preparing this research were provided, in part, by the Province of Ontario, the Government of Canada through CIFAR, and companies sponsoring the Vector Institute (\url{www.vectorinstitute.ai/partnerships/}).

%% file: sec/X_suppl.tex
\clearpage
\ifdefined\arxivversion\else\setcounter{page}{1}\fi
\maketitlesupplementary

\input{fig/tab_efficiency_formulas}

\section{Additional Results}
\label{sec:additional-results}For additional video results please see our \href{https://momo-4d.github.io}{project page}.

\section{Per-scene results}

\Cref{tab:num-bases} gives the number of bases our method chooses for each scene.
\input{fig/tab_num_bases}
\section{Initialization of a New Basis}
\label{sec:suppl-init}This section provides more details on how a new basis is initialized when basis $b$ is split (\cref{sec:split-init} of the main paper). As shown in our ablations in \cref{sec:ablations}, the initialization of the new basis matters for the success of our method.

\paragraph{Procrustes-informed clone.}
We initialize the new basis to best explain the movers' residual. For every frame
we solve, over rotations $\mathbf{R}$ and translations $\mathbf{t}$, the weighted Procrustes problem~\cite{umeyama1991least}
\begin{equation}
  (\mathbf{R}_t, \mathbf{t}_t) = \operatorname*{arg\,min}_{\mathbf{R},\mathbf{t}}
  \sum_{\mathcal{G}_b} \rho_g(t)
  \lVert \mathbf{R}\boldsymbol{\mu}_g(t) + \mathbf{t} - \tilde{\mathbf{p}}_g(t) \rVert^2 ,
  \label{eq:procrustes}
\end{equation}
with target $\tilde{\mathbf{p}}_g(t) = \boldsymbol{\mu}_g(t) - \bar{\mathbf{r}}_g(t)$. We optimize for the track shifted by its constant offset, as used for our residual calculations. For timesteps at which the track is invisible, we interpolate  $\mathbf{R}$ and $\mathbf{t}$ over the nearest visible frames. After the solve, we set the transformation matrix of the new basis with 
$\mathbf{T}^{(K+1)}_{c\to t} = [\mathbf{R}_t \,|\, \mathbf{t}_t]\, \mathbf{T}^{(b)}_{c\to t}$.

\paragraph{Soft hand-off of motion coefficients.}
After the basis transform is computed, we recompute the per-Gaussian coefficients, which must be updated as the coefficients are passed through a softmax. The tracks with the highest coefficients being basis $b$ (the "parent") share their weights with the new basis, $K+1$ (the "clone"). The new weights are determined by how well each of the parent and clone bases explain the motion of the tracks. Let $\delta_g = \varepsilon^{\mathrm{par}}_g - \varepsilon^{\mathrm{cl}}_g$ be the
difference between the errors of $g$ following the parent and the clone, respectively, and
$s_g = \delta_g / (\tfrac{1}{2} \operatorname{med}_{\mathcal{M}_{b}} \lvert \delta \rvert)$. For $g \in \mathcal{M}_{b}$ we set
\begin{equation}
  \begin{aligned}
  l^{(K+1)}_g &= l^{(b)}_g + \log \sigma(s_g) , \\
  l^{(b)}_g &\leftarrow l^{(b)}_g + \log \sigma(-s_g) ,
  \end{aligned}
  \label{eq:handoff}
\end{equation}
with $\sigma$ the logistic function. Since $\sigma(s) + \sigma(-s) = 1$, the total weight of the pair is that of the
parent before the split. The clone receives the share $\sigma(s_g)$, so a Gaussian explained equally well by both is shared
evenly instead of being assigned. Gaussians outside $\mathcal{M}_{b}$ receive a very small logit 
such that after softmax, its coefficient is close to 0. 

\section{Motion Parameters of Each Method}
\label{sec:suppl-params}
\Cref{tab:efficiency-formulas} provides a theoretical analysis to the number of motion parameters of each method to complement the empirical efficiency metrics in \cref{tab:sota-nvs}. The table is ordered in descending order from most to least number of parameters, and the descriptions below in ascending order. In the formulae, we omit the 14 standard Gaussian parameters (position, rotation, scale, opacity, color), the background parameters, and cameras, as they do not contribute to motion modelling.

\textbf{Ours.} MoMo takes $BG + 9BT$ parameters: a coefficient per basis for each of the $G$ moving Gaussians, and a rotation and a translation, 9 numbers, per basis in each of the $T$ frames. $B$ is determined adaptively for each scene.

\textbf{Shape of Motion~\cite{wang2025shape}.} SoM takes the same number of parameters as MoMo, with $B$ fixed at 10.

\textbf{HiMoR~\cite{liang2025himor}. }HiMoR introduces a Hierarchical Motion Representation which uses a tree structure with two layers -- first layer nodes $N_1$ capture global coarse motion while second layer nodes $N_2$ capture refined local motion. Each node stores 9 parameters for rotation and translation. The Gaussians interpolate the nearest nodes rather than storing coefficients, hence why there is no $G$ term. The root contains 10 global bases, resulting in $9T\times10$. Each $N_1$ node stores a position, radius, and coefficients for each of the root's bases to blend each of the root basis' motion, resulting in $14N_1$. Each $N_1$ node also stores five $N_2$ nodes. Similarly, each $N_2$ node stores a position, radius, and coefficients for each of its $N_1$ node, thus giving $9N_2$.

\textbf{Motion Scale~\cite{zhou2026motionscale}.} Motion Scale employs an adaptive cluster-based motion field. Each cluster consists of a global transformation and $F$ local refinement bases. Every Gaussian only belongs to a single cluster. Each basis has 9 parameters for rotation and translation plus a 3D centre for $(9(F{+}1)T + 3)C$.

\textbf{MoSca~\cite{lei2025mosca}}. MoSca uses a Motion Scaffold graph of $M$ nodes, where each node is intuitively a 6 DoF trajectory that captures the low-rank motion of a scene, similar to a basis in our method. $M$ is much smaller than the number of Gaussians. Each node consists of $T$ transformations and a global control radius, thus resulting in $(7T + 1)\,M$ parameters for the graph. Each Gaussian carries 16 skinning weights and a dynamic logit for $17G$.

\textbf{Gaussian Marbles~\cite{stearns2024dynamic}.} Gaussian Marbles uses isotropic Gaussians for each of $T_w$ frames of the window that marble exists in, each with its own 3D offset.

\input{sec/X_suppl_impl}

\section{Feedforward Model Inputs}

MoMo can also be used on the priors output from feedforward models. We pass the input videos through D4RT~\cite{zhang2026efficiently} to obtain camera, depth, 2D track, and point maps. We lift the 2D tracks to 3D similar using the depth. Then we apply our progressive motion bases initialization to these 3D tracks.

Qualitative results are shown in \cref{fig:d4rt}. We show the reconstruction results of foreground only, since the feedforward model output contains inconsistencies in the point clouds between processing windows that we do not optimize for over the background, which causes the background to appear blurry. Our method does not aim to resolve this problem. We demonstrate that our method can effectively use a small number of parameters to reconstruct a scene from the point cloud output by a feedforward model. We provide a much more efficient representation than naively initializing Gaussians from the point clouds output by feedforward models. Quantitative evaluation metrics are not provided as the D4RT predicted training camera intrinsics are inconsistent with the dataset's. 
\input{fig/d4rt_momo}

%% file: fig/tab_efficiency_formulas.tex
\begin{table}[t]
  \centering
  \footnotesize
  \adjustbox{max width=\linewidth}{%
  \begin{tabular}{@{}llrr@{}}
    \toprule
     & & \multicolumn{2}{c}{\#Params\,$\downarrow$} \\
    \cmidrule(l){3-4}
    Method & Motion parameters & DyCheck & NVIDIA \\
    \midrule
    Gaussian Marbles~\cite{stearns2024dynamic} & $3T_w\,G$ & 109.02M & 28.39M \\
    MoSca~\cite{lei2025mosca} & $17G + (7T + 1)\,M$ & 11.59M & 10.49M \\
    MotionScale~\cite{zhou2026motionscale} & $FG + (9(F{+}1)T + 3)C$ & 7.63M & 4.79M \\
    HiMoR~\cite{liang2025himor} & $9T(10 + 5N_1) + 14N_1 + 9N_2$ & 2.43M & 0.89M \\
    Shape of Motion~\cite{wang2025shape} & $BG + 9BT$, $B=10$ & 1.81M & 0.67M \\
    \midrule
    Ours & $BG + 9BT$, $B\le10$ & \textbf{1.43M} & \textbf{0.43M} \\
    \bottomrule
  \end{tabular}}
  \caption{Number of parameters in the motion model of every baseline.}

\label{tab:efficiency-formulas}
\end{table}

%% file: fig/tab_num_bases.tex
\begin{table}[t]
  \centering
  \footnotesize
  \begin{tabular}{@{}lc@{\hspace{2em}}lc@{}}
    \toprule
    \multicolumn{2}{c}{DyCheck} & \multicolumn{2}{c}{NVIDIA} \\
    \cmidrule(r){1-2} \cmidrule(l){3-4}
    Scene & $B$ & Scene & $B$ \\
    \midrule
    apple & 5 & Balloon1 & 4 \\
    teddy & 8 & Balloon2 & 6 \\
    spin & 8.7 & Jumping & 8 \\
    paper-windmill & 8.7 & Playground & 7 \\
    block & 10 & Skating & 5 \\
     & & Truck & 6 \\
     & & Umbrella & 6 \\
    \midrule
    Average & 8.1 & Average & 6.0 \\
    \bottomrule
  \end{tabular}
  \caption{\ Number of bases $B$ our method chooses for each scene of DyCheck\protect~\cite{gao2022dynamic} and NVIDIA
    ~\cite{yoon2020novel}, averaged over 3 seeds.}
  \label{tab:num-bases}
\end{table}

%% file: sec/X_suppl_impl.tex
\section{Implementation Details}
\label{sec:suppl-impl}

We initialize the first basis of MoMo with identity rotation and zero translation at every frame, plus a Gaussian noise with $\sigma = 10^{-3}$ on the 6D rotation and $10^{-4}$ on the translation. All tracks initially have their logits set to 0. We use 200 Adam iterations for optimizing each basis, and 1000 iterations for the final fit of all bases simultaneously. We use learning rates of $10^{-2}$ for rotations, $3 \cdot 10^{-2}$ for translations and $10^{-2}$ for logits. The learning rate is decayed exponentially by $10\times$ over the 200 steps. Following SoM~\cite{wang2025shape}, we sample 40,000 tracks for the optimization from foreground tracks and remove those whose canonical position is farther from the median than the 95th percentile, and use the loss from their track initialization stage. The photometric training follows as SoM, with the difference being how the bases are initialized. We use 
500 epochs, batches of 8 frames, 40{,}000 foreground Gaussians initialized from the tracks and 100{,}000 background
Gaussians. Furthermore, unlike SoM, we do not optimize camera parameters during photometric training.

%% file: fig/d4rt_momo.tex
\newcommand{\dfrt}[2]{%
  \begin{minipage}[c]{0.49\textwidth}
    \includegraphics[width=0.325\linewidth]{img/d4rt/#1_gt.jpg}\hfill
    \includegraphics[width=0.325\linewidth]{img/d4rt/#1_rgb.jpg}\hfill
    \begin{tikzpicture}[baseline=(im.south)]
      \node[inner sep=0, anchor=south west] (im) {\includegraphics[width=0.325\linewidth]{img/d4rt/#1_coefs.jpg}};
      \node[anchor=north east, inner sep=1.5pt, font=\small, fill=white, fill opacity=0.8, text opacity=1] at ([xshift=-1pt, yshift=-1pt]im.north east) {$B = #2$};
    \end{tikzpicture}
  \end{minipage}}
\newcommand{\dfrthead}{\begin{minipage}{0.49\textwidth}\footnotesize
  \makebox[0.325\linewidth]{GT training view}\hfill\makebox[0.325\linewidth]{Novel view}\hfill\makebox[0.325\linewidth]{Motion coefficients}\end{minipage}}
\begin{figure*}[t]
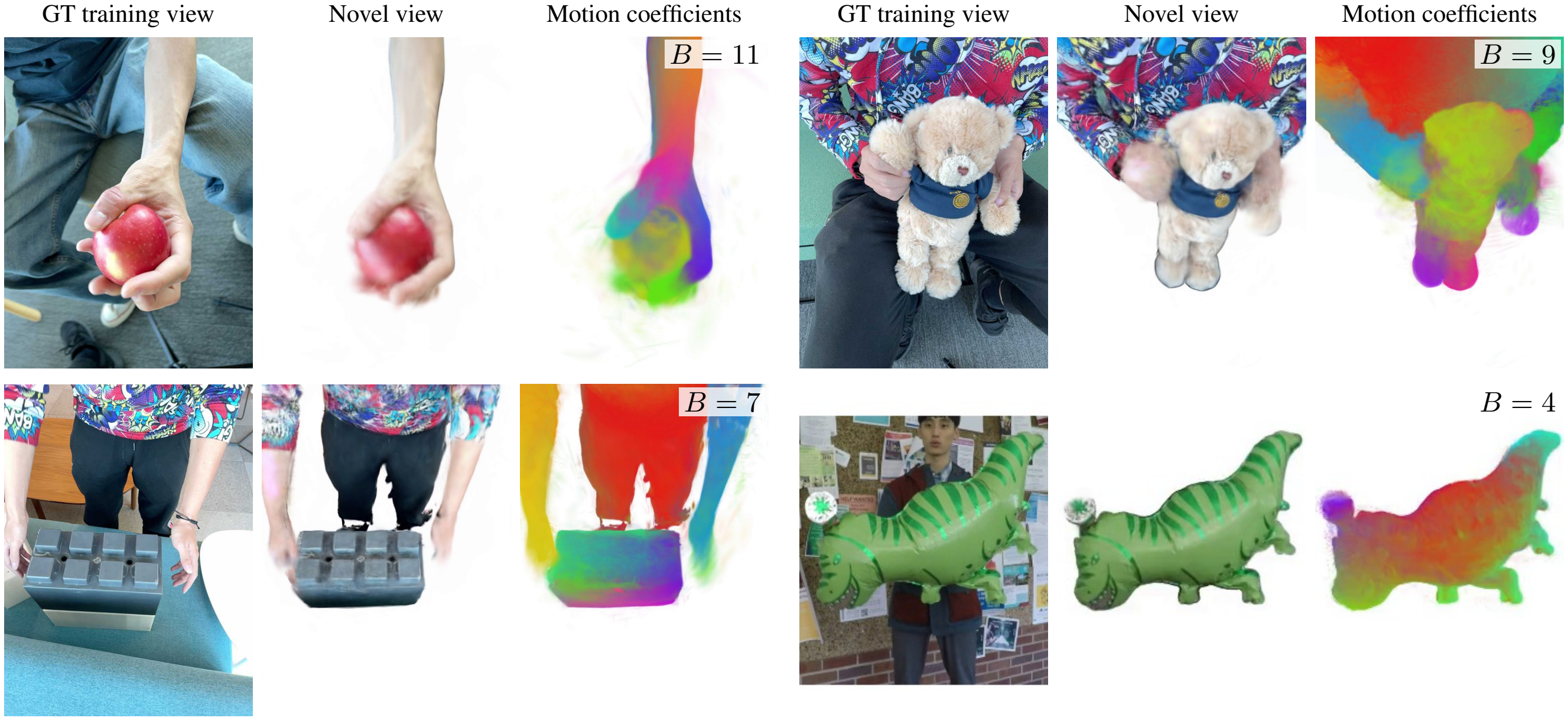

  \centering
  \dfrthead\hfill\dfrthead\\[2pt]
  \dfrt{apple}{11}\hfill\dfrt{teddy}{9}\\[4pt]
  \dfrt{block}{7}\hfill\dfrt{Balloon1}{4}
  \caption{\ \textbf{MoMo on D4RT~\cite{zhang2026efficiently} inputs}, foreground only. Left: Training frame. Middle: Novel view RGB. Right: Novel view coefficients.
    }
  \label{fig:d4rt}
\end{figure*}

%% file: main.bbl
\begin{thebibliography}{54}
\providecommand{\natexlab}[1]{#1}
\providecommand{\url}[1]{\texttt{#1}}
\expandafter\ifx\csname urlstyle\endcsname\relax
  \providecommand{\doi}[1]{doi: #1}\else
  \providecommand{\doi}{doi: \begingroup \urlstyle{rm}\Url}\fi

\bibitem[Akhter et~al.(2011)Akhter, Sheikh, Khan, and
  Kanade]{akhter2010trajectory}
Ijaz Akhter, Yaser Sheikh, Sohaib Khan, and Takeo Kanade.
\newblock Trajectory space: A dual representation for nonrigid structure from
  motion.
\newblock \emph{IEEE TPAMI}, 2011.

\bibitem[Bregler et~al.(2000)Bregler, Hertzmann, and
  Biermann]{bregler2000recovering}
Christoph Bregler, Aaron Hertzmann, and Henning Biermann.
\newblock Recovering non-rigid {3D} shape from image streams.
\newblock In \emph{CVPR}, 2000.

\bibitem[Doersch et~al.(2023)Doersch, Yang, Vecerik, Gokay, Gupta, Aytar,
  Carreira, and Zisserman]{doersch2023tapir}
Carl Doersch, Yi Yang, Mel Vecerik, Dilara Gokay, Ankush Gupta, Yusuf Aytar,
  Joao Carreira, and Andrew Zisserman.
\newblock {TAPIR}: Tracking any point with per-frame initialization and
  temporal refinement.
\newblock In \emph{ICCV}, 2023.

\bibitem[Doersch et~al.(2024)Doersch, Luc, Yang, Gokay, Koppula, Gupta,
  Heyward, Rocco, Goroshin, Carreira, and Zisserman]{doersch2024bootstap}
Carl Doersch, Pauline Luc, Yi Yang, Dilara Gokay, Skanda Koppula, Ankush Gupta,
  Joseph Heyward, Ignacio Rocco, Ross Goroshin, Joao Carreira, and Andrew
  Zisserman.
\newblock {BootsTAP}: Bootstrapped training for tracking-any-point.
\newblock In \emph{ACCV}, 2024.

\bibitem[Gao et~al.(2022)Gao, Li, Tulsiani, Russell, and
  Kanazawa]{gao2022dynamic}
Hang Gao, Ruilong Li, Shubham Tulsiani, Bryan Russell, and Angjoo Kanazawa.
\newblock Monocular dynamic view synthesis: A reality check.
\newblock In \emph{NeurIPS}, 2022.

\bibitem[Guo et~al.(2026)Guo, Hsu, Ding, and Zhang]{guo2026uncertainty}
Fengzhi Guo, Chih-Chuan Hsu, Sihao Ding, and Cheng Zhang.
\newblock {USplat4D}: Uncertainty matters in dynamic gaussian splatting for
  monocular {4D} reconstruction.
\newblock In \emph{ICLR}, 2026.

\bibitem[Huang et~al.(2024)Huang, Sun, Yang, Lyu, Cao, and Qi]{huang2024sc}
Yi-Hua Huang, Yang-Tian Sun, Ziyi Yang, Xiaoyang Lyu, Yan-Pei Cao, and Xiaojuan
  Qi.
\newblock {SC-GS}: Sparse-controlled gaussian splatting for editable dynamic
  scenes.
\newblock In \emph{CVPR}, 2024.

\bibitem[James and Twigg(2005)]{james2005skinning}
Doug~L James and Christopher~D Twigg.
\newblock Skinning mesh animations.
\newblock \emph{ACM TOG}, 2005.

\bibitem[Karaev et~al.(2025)Karaev, Makarov, Wang, Neverova, Vedaldi, and
  Rupprecht]{karaev2024cotracker3}
Nikita Karaev, Yuri Makarov, Jianyuan Wang, Natalia Neverova, Andrea Vedaldi,
  and Christian Rupprecht.
\newblock {CoTracker3}: Simpler and better point tracking by pseudo-labelling
  real videos.
\newblock In \emph{ICCV}, 2025.

\bibitem[Karhade et~al.(2026)Karhade, Keetha, Zhang, Gupta, Sharma, Scherer,
  and Ramanan]{karhade2026any4d}
Jay Karhade, Nikhil Keetha, Yuchen Zhang, Tanisha Gupta, Akash Sharma,
  Sebastian Scherer, and Deva Ramanan.
\newblock {Any4D}: Unified feed-forward metric {4D} reconstruction.
\newblock In \emph{CVPR}, 2026.

\bibitem[Kerbl et~al.(2023)Kerbl, Kopanas, Leimk{\"u}hler, and
  Drettakis]{kerbl20233d}
Bernhard Kerbl, Georgios Kopanas, Thomas Leimk{\"u}hler, and George Drettakis.
\newblock {3D} gaussian splatting for real-time radiance field rendering.
\newblock \emph{ACM TOG}, 2023.

\bibitem[Kingma and Ba(2015)]{kingma2015adam}
Diederik~P. Kingma and Jimmy Ba.
\newblock Adam: A method for stochastic optimization.
\newblock In \emph{ICLR}, 2015.

\bibitem[Kirillov et~al.(2023)Kirillov, Mintun, Ravi, Mao, Rolland, Gustafson,
  Xiao, Whitehead, Berg, Lo, Doll{\'a}r, and Girshick]{kirillov2023segment}
Alexander Kirillov, Eric Mintun, Nikhila Ravi, Hanzi Mao, Chloe Rolland, Laura
  Gustafson, Tete Xiao, Spencer Whitehead, Alexander~C Berg, Wan-Yen Lo, Piotr
  Doll{\'a}r, and Ross Girshick.
\newblock Segment anything.
\newblock In \emph{ICCV}, 2023.

\bibitem[Kratimenos et~al.(2024)Kratimenos, Lei, and
  Daniilidis]{kratimenos2024dynmf}
Agelos Kratimenos, Jiahui Lei, and Kostas Daniilidis.
\newblock {DynMF}: Neural motion factorization for real-time dynamic view
  synthesis with {3D} gaussian splatting.
\newblock In \emph{ECCV}, 2024.

\bibitem[Le and Deng(2012)]{le2012smooth}
Binh~Huy Le and Zhigang Deng.
\newblock Smooth skinning decomposition with rigid bones.
\newblock \emph{ACM TOG}, 2012.

\bibitem[Le and Deng(2014)]{le2014robust}
Binh~Huy Le and Zhigang Deng.
\newblock Robust and accurate skeletal rigging from mesh sequences.
\newblock \emph{ACM TOG}, 2014.

\bibitem[Lei et~al.(2025{\natexlab{a}})Lei, Genova, Kopanas, Snavely, and
  Guibas]{lei2025momaps}
Jiahui Lei, Kyle Genova, George Kopanas, Noah Snavely, and Leonidas Guibas.
\newblock {MoMaps}: Semantics-aware scene motion generation with motion maps.
\newblock In \emph{ICCV}, 2025{\natexlab{a}}.

\bibitem[Lei et~al.(2025{\natexlab{b}})Lei, Weng, Harley, Guibas, and
  Daniilidis]{lei2025mosca}
Jiahui Lei, Yijia Weng, Adam~W Harley, Leonidas Guibas, and Kostas Daniilidis.
\newblock {MoSca}: Dynamic gaussian fusion from casual videos via {4D} motion
  scaffolds.
\newblock In \emph{CVPR}, 2025{\natexlab{b}}.

\bibitem[Leroy et~al.(2024)Leroy, Cabon, and Revaud]{leroy2024grounding}
Vincent Leroy, Yohann Cabon, and J{\'e}r{\^o}me Revaud.
\newblock Grounding image matching in {3D} with {MASt3R}.
\newblock In \emph{ECCV}, 2024.

\bibitem[Li et~al.(2024)Li, Chen, Li, and Xu]{li2024spacetime}
Zhan Li, Zhang Chen, Zhong Li, and Yi Xu.
\newblock Spacetime gaussian feature splatting for real-time dynamic view
  synthesis.
\newblock In \emph{CVPR}, 2024.

\bibitem[Li et~al.(2025)Li, Tucker, Cole, Wang, Jin, Ye, Kanazawa, Holynski,
  and Snavely]{li2025megasam}
Zhengqi Li, Richard Tucker, Forrester Cole, Qianqian Wang, Linyi Jin, Vickie
  Ye, Angjoo Kanazawa, Aleksander Holynski, and Noah Snavely.
\newblock {MegaSaM}: Accurate, fast, and robust structure and motion from
  casual dynamic videos.
\newblock In \emph{CVPR}, 2025.

\bibitem[Liang et~al.(2025)Liang, Xu, and Kikuchi]{liang2025himor}
Yiming Liang, Tianhan Xu, and Yuta Kikuchi.
\newblock {HiMoR}: Monocular deformable gaussian reconstruction with
  hierarchical motion representation.
\newblock In \emph{CVPR}, 2025.

\bibitem[Lin et~al.(2026{\natexlab{a}})Lin, Lin, Pan, Yu, Hu, Yan, Fragkiadaki,
  and Mu]{lin2026movies}
Chenguo Lin, Yuchen Lin, Panwang Pan, Yifan Yu, Tao Hu, Honglei Yan, Katerina
  Fragkiadaki, and Yadong Mu.
\newblock {MoVieS}: Motion-aware {4D} dynamic view synthesis in one second.
\newblock In \emph{CVPR}, 2026{\natexlab{a}}.

\bibitem[Lin et~al.(2026{\natexlab{b}})Lin, Chen, Liew, Chen, Li, Zhao, Peng,
  Guo, Zhou, Shi, Feng, and Kang]{lin2025depth}
Haotong Lin, Sili Chen, Jun~Hao Liew, Donny~Y Chen, Zhenyu Li, Yang Zhao, Sida
  Peng, Hengkai Guo, Xiaowei Zhou, Guang Shi, Jiashi Feng, and Bingyi Kang.
\newblock Depth anything 3: Recovering the visual space from any views.
\newblock In \emph{ICLR}, 2026{\natexlab{b}}.

\bibitem[Lin et~al.(2024)Lin, Dai, Zhu, and Yao]{lin2024gaussian}
Youtian Lin, Zuozhuo Dai, Siyu Zhu, and Yao Yao.
\newblock Gaussian-flow: {4D} reconstruction with dynamic {3D} gaussian
  particle.
\newblock In \emph{CVPR}, 2024.

\bibitem[Ma et~al.(2025)Ma, Chen, Yu, Bi, Zhang, Chen, Xu, Yang, Xu,
  Sunkavalli, Bansal, Chai, and Tan]{ma20264d}
Ziqiao Ma, Xuweiyi Chen, Shoubin Yu, Sai Bi, Kai Zhang, Ziwen Chen, Sihan Xu,
  Jianing Yang, Zexiang Xu, Kalyan Sunkavalli, Mohit Bansal, Joyce Chai, and
  Hao Tan.
\newblock {4D-LRM}: Large space-time reconstruction model from and to any view
  at any time.
\newblock In \emph{NeurIPS}, 2025.

\bibitem[Mildenhall et~al.(2022)Mildenhall, Srinivasan, Tancik, Barron,
  Ramamoorthi, and Ng]{mildenhall2021nerf}
Ben Mildenhall, Pratul~P Srinivasan, Matthew Tancik, Jonathan~T Barron, Ravi
  Ramamoorthi, and Ren Ng.
\newblock {NeRF}: Representing scenes as neural radiance fields for view
  synthesis.
\newblock \emph{Commun. ACM}, 2022.

\bibitem[Perazzi et~al.(2016)Perazzi, Pont-Tuset, McWilliams, Van~Gool, Gross,
  and Sorkine-Hornung]{perazzi2016benchmark}
Federico Perazzi, Jordi Pont-Tuset, Brian McWilliams, Luc Van~Gool, Markus
  Gross, and Alexander Sorkine-Hornung.
\newblock A benchmark dataset and evaluation methodology for video object
  segmentation.
\newblock In \emph{CVPR}, 2016.

\bibitem[Piccinelli et~al.(2024)Piccinelli, Yang, Sakaridis, Segu, Li,
  Van~Gool, and Yu]{piccinelli2024unidepth}
Luigi Piccinelli, Yung-Hsu Yang, Christos Sakaridis, Mattia Segu, Siyuan Li,
  Luc Van~Gool, and Fisher Yu.
\newblock {UniDepth}: Universal monocular metric depth estimation.
\newblock In \emph{CVPR}, 2024.

\bibitem[Ravi et~al.(2025)Ravi, Gabeur, Hu, Hu, Ryali, Ma, Khedr, R{\"a}dle,
  Rolland, Gustafson, Mintun, Pan, Alwala, Carion, Wu, Girshick, Dollar, and
  Feichtenhofer]{ravi2025sam}
Nikhila Ravi, Valentin Gabeur, Yuan-Ting Hu, Ronghang Hu, Chaitanya Ryali,
  Tengyu Ma, Haitham Khedr, Roman R{\"a}dle, Chloe Rolland, Laura Gustafson,
  Eric Mintun, Junting Pan, Kalyan~Vasudev Alwala, Nicolas Carion, Chao-Yuan
  Wu, Ross Girshick, Piotr Dollar, and Christoph Feichtenhofer.
\newblock {SAM} 2: Segment anything in images and videos.
\newblock In \emph{ICLR}, 2025.

\bibitem[Schonberger and Frahm(2016)]{schonberger2016structure}
Johannes~L Schonberger and Jan-Michael Frahm.
\newblock Structure-from-motion revisited.
\newblock In \emph{CVPR}, 2016.

\bibitem[Stearns et~al.(2024)Stearns, Harley, Uy, Dubost, Tombari, Wetzstein,
  and Guibas]{stearns2024dynamic}
Colton Stearns, Adam Harley, Mikaela Uy, Florian Dubost, Federico Tombari,
  Gordon Wetzstein, and Leonidas Guibas.
\newblock Dynamic gaussian marbles for novel view synthesis of casual monocular
  videos.
\newblock In \emph{SIGGRAPH Asia}, 2024.

\bibitem[Tomasi and Kanade(1992)]{tomasi1992shape}
Carlo Tomasi and Takeo Kanade.
\newblock Shape and motion from image streams under orthography: a
  factorization method.
\newblock \emph{IJCV}, 1992.

\bibitem[Torresani et~al.(2008)Torresani, Hertzmann, and
  Bregler]{torresani2008nonrigid}
Lorenzo Torresani, Aaron Hertzmann, and Christoph Bregler.
\newblock Nonrigid structure-from-motion: Estimating shape and motion with
  hierarchical priors.
\newblock \emph{IEEE TPAMI}, 2008.

\bibitem[Ueda et~al.(2000)Ueda, Nakano, Ghahramani, and Hinton]{ueda2000smem}
Naonori Ueda, Ryohei Nakano, Zoubin Ghahramani, and Geoffrey~E. Hinton.
\newblock {SMEM} algorithm for mixture models.
\newblock \emph{Neural Computation}, 2000.

\bibitem[Umeyama(1991)]{umeyama1991least}
Shinji Umeyama.
\newblock Least-squares estimation of transformation parameters between two
  point patterns.
\newblock \emph{IEEE TPAMI}, 1991.

\bibitem[Wang et~al.(2026{\natexlab{a}})Wang, Chen, Zhang, Karaev,
  Sch{\"o}nberger, Labatut, Bojanowski, Novotny, Vedaldi, and
  Rupprecht]{wang2026vggt}
Jianyuan Wang, Minghao Chen, Shangzhan Zhang, Nikita Karaev, Johannes
  Sch{\"o}nberger, Patrick Labatut, Piotr Bojanowski, David Novotny, Andrea
  Vedaldi, and Christian Rupprecht.
\newblock {VGGT-$\Omega$}.
\newblock In \emph{CVPR}, 2026{\natexlab{a}}.

\bibitem[Wang et~al.(2025{\natexlab{a}})Wang, Ye, Gao, Zeng, Austin, Li, and
  Kanazawa]{wang2025shape}
Qianqian Wang, Vickie Ye, Hang Gao, Weijia Zeng, Jake Austin, Zhengqi Li, and
  Angjoo Kanazawa.
\newblock Shape of motion: {4D} reconstruction from a single video.
\newblock In \emph{ICCV}, 2025{\natexlab{a}}.

\bibitem[Wang et~al.(2025{\natexlab{b}})Wang, Yang, Shen, Jiang, and
  Wang]{wang2025gflow}
Shizun Wang, Xingyi Yang, Qiuhong Shen, Zhenxiang Jiang, and Xinchao Wang.
\newblock {GFlow}: Recovering {4D} world from monocular video.
\newblock In \emph{AAAI}, 2025{\natexlab{b}}.

\bibitem[Wang et~al.(2026{\natexlab{b}})Wang, Zhou, Zhu, Chang, Zhou, Li, Chen,
  Pang, Shen, and He]{wang2026pi}
Yifan Wang, Jianjun Zhou, Haoyi Zhu, Wenzheng Chang, Yang Zhou, Zizun Li, Junyi
  Chen, Jiangmiao Pang, Chunhua Shen, and Tong He.
\newblock {$\pi^3$}: Permutation-equivariant visual geometry learning.
\newblock In \emph{ICLR}, 2026{\natexlab{b}}.

\bibitem[Wang et~al.(2004)Wang, Bovik, Sheikh, and Simoncelli]{wang2004image}
Zhou Wang, Alan~C. Bovik, Hamid~R. Sheikh, and Eero~P. Simoncelli.
\newblock Image quality assessment: from error visibility to structural
  similarity.
\newblock \emph{IEEE Transactions on Image Processing}, 13\penalty0
  (4):\penalty0 600--612, 2004.

\bibitem[Wu et~al.(2024)Wu, Yi, Fang, Xie, Zhang, Wei, Liu, Tian, and
  Wang]{wu20244d}
Guanjun Wu, Taoran Yi, Jiemin Fang, Lingxi Xie, Xiaopeng Zhang, Wei Wei, Wenyu
  Liu, Qi Tian, and Xinggang Wang.
\newblock {4D} gaussian splatting for real-time dynamic scene rendering.
\newblock In \emph{CVPR}, 2024.

\bibitem[Yang et~al.(2021)Yang, Sun, Jampani, Vlasic, Cole, Chang, Ramanan,
  Freeman, and Liu]{yang2021lasr}
Gengshan Yang, Deqing Sun, Varun Jampani, Daniel Vlasic, Forrester Cole, Huiwen
  Chang, Deva Ramanan, William~T Freeman, and Ce Liu.
\newblock {LASR}: Learning articulated shape reconstruction from a monocular
  video.
\newblock In \emph{CVPR}, 2021.

\bibitem[Yang et~al.(2022)Yang, Vo, Neverova, Ramanan, Vedaldi, and
  Joo]{yang2022banmo}
Gengshan Yang, Minh Vo, Natalia Neverova, Deva Ramanan, Andrea Vedaldi, and
  Hanbyul Joo.
\newblock {BANMo}: Building animatable {3D} neural models from many casual
  videos.
\newblock In \emph{CVPR}, 2022.

\bibitem[Yang et~al.(2024{\natexlab{a}})Yang, Kang, Huang, Xu, Feng, and
  Zhao]{depthanything}
Lihe Yang, Bingyi Kang, Zilong Huang, Xiaogang Xu, Jiashi Feng, and Hengshuang
  Zhao.
\newblock Depth anything: Unleashing the power of large-scale unlabeled data.
\newblock In \emph{CVPR}, 2024{\natexlab{a}}.

\bibitem[Yang et~al.(2024{\natexlab{b}})Yang, Gao, Zhou, Jiao, Zhang, and
  Jin]{yang2024deformable}
Ziyi Yang, Xinyu Gao, Wen Zhou, Shaohui Jiao, Yuqing Zhang, and Xiaogang Jin.
\newblock Deformable {3D} gaussians for high-fidelity monocular dynamic scene
  reconstruction.
\newblock In \emph{CVPR}, 2024{\natexlab{b}}.

\bibitem[Ye et~al.(2025)Ye, Li, Kerr, Turkulainen, Yi, Pan, Seiskari, Ye, Hu,
  Tancik, and Kanazawa]{ye2025gsplat}
Vickie Ye, Ruilong Li, Justin Kerr, Matias Turkulainen, Brent Yi, Zhuoyang Pan,
  Otto Seiskari, Jianbo Ye, Jeffrey Hu, Matthew Tancik, and Angjoo Kanazawa.
\newblock gsplat: An open-source library for gaussian splatting.
\newblock \emph{JMLR}, 2025.

\bibitem[Yoon et~al.(2020)Yoon, Kim, Gallo, Park, and Kautz]{yoon2020novel}
Jae~Shin Yoon, Kihwan Kim, Orazio Gallo, Hyun~Soo Park, and Jan Kautz.
\newblock Novel view synthesis of dynamic scenes with globally coherent depths
  from a monocular camera.
\newblock In \emph{CVPR}, 2020.

\bibitem[Zhang et~al.(2026)Zhang, Le~Moing, Koppula, Rocco, Momeni, Xie, Sun,
  Sukthankar, Barral, Hadsell, Ghahramani, Zisserman, Zhang, and
  Sajjadi]{zhang2026efficiently}
Chuhan Zhang, Guillaume Le~Moing, Skanda Koppula, Ignacio Rocco, Liliane
  Momeni, Junyu Xie, Shuyang Sun, Rahul Sukthankar, Jo{\"e}lle~K Barral, Raia
  Hadsell, Zoubin Ghahramani, Andrew Zisserman, Junlin Zhang, and Mehdi S.~M.
  Sajjadi.
\newblock Efficiently reconstructing dynamic scenes one {D4RT} at a time.
\newblock In \emph{CVPR}, 2026.

\bibitem[Zhang et~al.(2018)Zhang, Isola, Efros, Shechtman, and
  Wang]{zhang2018unreasonable}
Richard Zhang, Phillip Isola, Alexei~A. Efros, Eli Shechtman, and Oliver Wang.
\newblock The unreasonable effectiveness of deep features as a perceptual
  metric.
\newblock In \emph{CVPR}, 2018.

\bibitem[Zhang et~al.(2025)Zhang, Chang, Liu, and Boularias]{zhang2025motion}
Xinyu Zhang, Haonan Chang, Yuhan Liu, and Abdeslam Boularias.
\newblock Motion blender gaussian splatting for dynamic scene reconstruction.
\newblock In \emph{PMLR}, 2025.

\bibitem[Zhou and Lee(2026)]{zhou2026motionscale}
Haoran Zhou and Gim~Hee Lee.
\newblock {MotionScale}: Reconstructing appearance, geometry, and motion of
  dynamic scenes with scalable {4D} gaussian splatting.
\newblock In \emph{CVPR}, 2026.

\bibitem[Zhou et~al.(2025)Zhou, Ren, Weng, Zhang, Wang, Xu, Fan, You, Wang,
  Guibas, and Kadambi]{zhou2025feature4x}
Shijie Zhou, Hui Ren, Yijia Weng, Shuwang Zhang, Zhen Wang, Dejia Xu, Zhiwen
  Fan, Suya You, Zhangyang Wang, Leonidas Guibas, and Achuta Kadambi.
\newblock {Feature4X}: Bridging any monocular video to {4D} agentic {AI} with
  versatile gaussian feature fields.
\newblock In \emph{CVPR}, 2025.

\bibitem[Zhou et~al.(2019)Zhou, Barnes, Lu, Yang, and Li]{zhou2019continuity}
Yi Zhou, Connelly Barnes, Jingwan Lu, Jimei Yang, and Hao Li.
\newblock On the continuity of rotation representations in neural networks.
\newblock In \emph{CVPR}, 2019.

\end{thebibliography}
